\documentclass{article}
\usepackage{iclr2027_conference,times}

\usepackage{amsmath,amsfonts,bm}

\def\eqref#1{equation~\ref{#1}}

\def\1{\bm{1}}

\DeclareMathAlphabet{\mathsfit}{\encodingdefault}{\sfdefault}{m}{sl}
\SetMathAlphabet{\mathsfit}{bold}{\encodingdefault}{\sfdefault}{bx}{n}

\usepackage{hyperref}
\hypersetup{hidelinks}
\usepackage{url}
\usepackage{booktabs}
\usepackage{graphicx}
\usepackage{amsmath}
\usepackage{multirow}
\usepackage{xcolor}
\usepackage{enumitem}
\usepackage{pifont}
\usepackage{CJKutf8}
\usepackage{subcaption}
\usepackage{fvextra}
\usepackage{microtype}

\usepackage[section]{placeins}

\usepackage{booktabs}
\usepackage{arydshln} 
\usepackage[table]{xcolor}

\usepackage{booktabs,graphicx,calc}
\usepackage{comment}

\newcommand{\sysname}{COMUS}

\title{Towards End-to-End Conversational Multi-Talker Speech-to-Speech Translation}

\author{%
\textbf{Haoyuan Yang}$^{1}$\thanks{Work done during an internship at Amazon.}\kern0.45em,
\textbf{Dongmei Wang}$^{2}$,
\textbf{Yang Liu}$^{2}$,
\textbf{Xiaohang Sun}$^{2}$,\\
\textbf{Fanjie Kong}$^{2}$,
\textbf{Zhu Liu}$^{2}$,
\textbf{Rohith Mysore Vijaya Kumar}$^{2}$,
\textbf{Yuzong Liu}$^{2}$ \\[4pt]
$^{1}$The University of Texas at Dallas, USA
\quad
$^{2}$Amazon, USA \\[2pt]
{\small\texttt{haoyuan.yang@utdallas.edu}} \\
{\small\texttt{\{dmwang,yangnliu,sunking,fanjikon,zhuzliu,kurohith,liuyuzon\}@amazon.com}}
}

\iclrfinalcopy

\begin{document}
\maketitle
\lhead{Accepted as a conference paper at ICLR 2027}
\begin{abstract}

We present \sysname, an end-to-end conversational multi-talker S2ST framework that jointly models speaker-attributed translation and speaker-consistent speech generation leveraging full conversational context. Built on Qwen3-Omni, COMUS adapts the Thinker to autoregressively predict a single stream of text, speaker-label, and BiCodec speech tokens, replacing the original multi-token speech-generation module. Specifically, given the entire recording, \sysname\ predicts speaker profile tokens for each speaker alongside semantic tokens tagged with speaker labels, indicating speaker turns within a single autoregressive generation process.
To provide the required supervision, we construct SODA-SoulX, comprising approximately  26K hours of paired speaker-consistent conversational speech across English and Chinese. Experiments on real conversational datasets, including AMI and AliMeeting, demonstrate that \sysname\ achieves speaker-attributed ASR-BLEU of 31.9 and 20.4 for English-to-Chinese and Chinese-to-English translation, respectively, outperforming most of the cascaded baselines. Further evaluations show translation advantages under noise and overlapping speech. Subjective listening tests show consistent advantages of \sysname\ in speaker similarity, translation accuracy and conversational naturalness over most cascaded baselines.

\end{abstract}


\section{Introduction}
End-to-end speech-to-speech translation (S2ST) directly translates spoken content into target-language speech~\citep{jia2019translatotron}. Beyond semantic accuracy, recent work has explored preserving speaker identity~\citep{jia2022translatotron2}, expressiveness~\citep{cheng2025uniss}, prosody~\citep{ulgen2026passt}, and isochrony~\citep{le2024transvip}, supporting natural cross-lingual communication and applications such as dubbing or real-time interpretation. Despite recent progress, translating complete conversations remains challenging: speakers recur across turns, semantics depend on context, and recordings may contain noisy and overlapping speech. Prior work has explored speaker turn-aware translation and multi-talker voice preservation through both end-to-end and modular-based approaches~\citep{jia2022translatotron2, zuluaga2023turnaware,zhao2026xtranslator}. However, jointly modeling speaker diarization, contextual translation, and speaker-consistent speech generation within a single model for complete conversations remains underexplored.

\begin{figure}[t]
    \centering
    \includegraphics[width=0.8\linewidth]{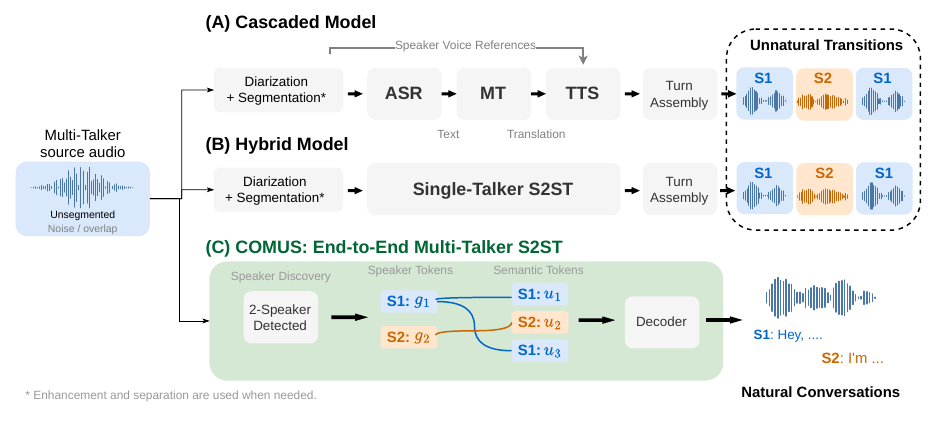}
    \caption{Comparison of cascaded and end-to-end approaches to multi-talker conversational S2ST.}
    \label{fig:pipe_compare}
\end{figure}

Translating multi-talker conversations requires more than rendering the source content as target-language speech: a system must also preserve the conversational structure and maintain consistent speaker characteristics across languages.
As shown in Fig.~\ref{fig:pipe_compare}, previous modular solutions fall into two main categories, both of which use speaker diarization as their first stage but differ thereafter. The fully cascaded method chains Automatic Speech Recognition (ASR), Machine Translation (MT) and Text-to-Speech synthesis (TTS), whereas the hybrid method relies on a single-talker S2ST model. Both optionally apply speech enhancement and separation to handle noisy or overlapping speech. However, this approach has several limitations: First, errors propagate and accumulate across different modules. Second, translating segments independently restricts access to cross-turn linguistic context and can disrupt natural transitions. Third, estimating voice conditions separately for each segment can produce inconsistent voices across a speaker's turns.

Developing a multi-talker S2ST model in an end-to-end manner raises several challenges.
(1) \emph{Speaker-attributed understanding}. The model must first identify who speaks what and when from the recording.
(2) \emph{Speaker-attributed generation}. The model must generate the translated speech for each turn in the corresponding speaker's voice while preserving the conversational context.
(3) \emph{Obtaining speaker-consistent parallel supervision}. Training requires paired source- and target-language conversational speech that preserve turn-level meaning and source-speaker voices, which are substantially harder to obtain than source recordings alone.

We propose \sysname, an end-to-end \textbf{CO}nversational \textbf{MU}lti-talker \textbf{S}2ST framework that jointly predicts speaker profiles for each speaker and semantic token sequences with speaker labels inserted at the start of each speaker's turn within a single autoregressive generation process. We adopt BiCodec to represent speech with global speaker tokens and semantic tokens. The predicted speaker profiles and semantic tokens are used to reconstruct the speech waveform via the BiCodec decoder~\citep{wang2025sparktts}. This unified formulation removes the need for external diarization or separation systems.
Our scalable data pipeline provides approximately 1.17 million synthetic conversation pairs, totaling 26K hours across English and Chinese. 
Both objective and subjective evaluations on real meeting data show that \sysname\ outperforms most baseline methods in speaker-attributed translation accuracy, voice similarity and conversational naturalness and achieves competitive perceptial quality compared with a strong, in-domain adapted S2TT+TTS system.
Our main contributions are:
\begin{itemize}
    \item We introduce \sysname, an end-to-end framework for conversational multi-talker S2ST, which takes a complete conversation as input, discovers its speakers, predicts one profile for each, generates speaker-labeled translated semantic tokens, and decodes each turn using its corresponding predicted profile to synthesize the target-language conversation.

    \item Using a scalable construction pipeline, we build SODA-SoulX, comprising approximately 1.17 million fully synthetic, speaker-consistent English--Chinese conversation pairs totaling 26K hours, together with 67,734 semi-real conversation pairs containing approximately 310 hours of real source speech for domain adaptation.

    \item Objective and subjective evaluations on real meetings show that \sysname\ improves speaker-attributed translation, speaker-turn accuracy, and conversational naturalness over most cascaded baselines while maintaining strong voice preservation. Further analyses characterize its robustness to noise and overlapping speech, as well as its strengths and limitations relative to a strong in-domain adapted S2TT+TTS baseline across varying conversation lengths.
\end{itemize}

\section{Related Work}

\paragraph{Speech-to-Speech Translation.}
Early S2ST systems were constructed as ASR--MT--TTS
cascades~\citep{nakamura2006atr}, while Translatotron introduced direct generation of target spectrograms~\citep{jia2019translatotron}. Subsequent advances include discrete speech units~\citep{lee2022units,popuri2022enhanced}, two-pass text-and-unit generation~\citep{inaguma2023unity}, and multilingual parallel corpora~\citep{jia2022cvss}. Speech-text pretraining~\citep{ao2022speecht5, rubenstein2023audiopalm} and multilingual S2ST~\citep{seamlessm4t2023,seamless2023} provide broader foundations for speech understanding and generation. Recent studies explore voice preservation and zero-shot generation~\citep{cheng2025uniss,zheng2025rosetta}, preservation of prosody~\citep{ulgen2026passt} and isochrony~\citep{le2024transvip}, and real-time translation~\citep{zhang2024streamspeech, labiausse2025hibiki}.

\paragraph{Real World Multi-Talker Speech Processing.} Conventionally, understanding multi-talker speech and enabling downstream tasks usually require dedicated multi-talker speech processing. To cope with real-world acoustic environment, speech enhancement and dereverberation are required ~\citep{nakatani2010wpe,hu2020dccrn}. Diarization is employed to address the ``who spoke when" problem, with relevant approaches including overlap-aware diarization and target speaker activity detection~\citep{fujita2019eend,
medennikov2020tsvad, wang2024pettsvad}.
More recently, joint diarization and transcription have been developed to tackle ``who spoke what and when", as exemplified by serialized transcription~\citep{kanda2020sot}. And most recently, speech language models have been adopted to jointly perform recognition and diarization~\citep{yin2025speakerlm,huo2026tagspeech, dai2026soulxtranscriber}. 
A particularly challenging aspect of multi-talker speech data is the overlapping speech, where two or more speakers talk simultaneously. Addressing this requires speech separation~\citep{hershey2016deepclustering, luo2019convtasnet,subakan2021sepformer}. 

\paragraph{Conversational Multi-Talker S2ST.} Existing multi-talker S2ST approaches mostly adopt a cascaded method that requires at least speaker diarization to segment speakers. Translatotron 2 uses concatenation-based augmentation to preserve voices across speaker turns, evaluating pairs of independently sampled utterances with a single speaker transition~\citep{jia2022translatotron2}. Speaker-turn-aware conversational speech translation jointly models recognition, translation, and speaker changes, but produces target-language text~\citep{zuluaga2023turnaware}. DiariST~\citep{MuYang2024Diarist} jointly performs streaming multi-talker speech-to-text translation and speaker diarization, but does not generate target speech. X-Translator~\citep{zhao2026xtranslator} supports long-form, multi-speaker S2ST through a modular cascade of streaming ASR, MT, online speaker-prompt management, and prompt-conditioned TTS. Seed LiveInterpret 2.0~\citep{cheng2025seedlive} reports streaming end-to-end S2ST with multi-speaker support and voice cloning, but does not separately quantify speaker attribution or voice preservation.

\section{COMUS: \textbf{CO}nversational \textbf{MU}lti-talker \textbf{S}2ST}
\label{sec:method}

\begin{figure}[t]
\begin{center}
\includegraphics[width=0.9\linewidth]{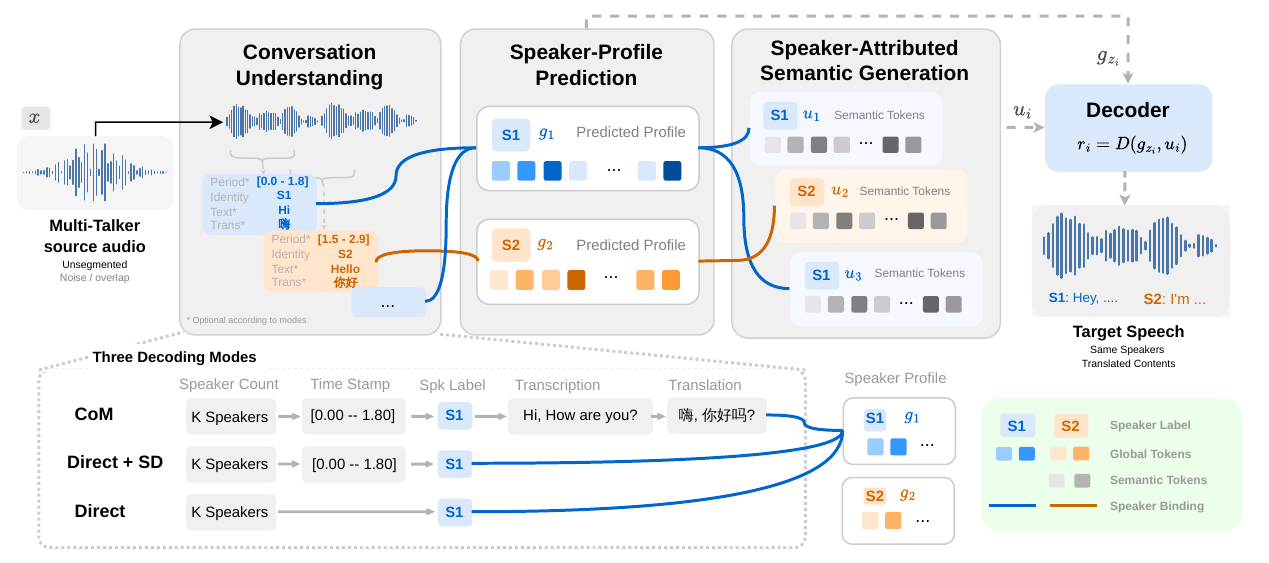}
\end{center}
\caption{Overview of speaker-attributed conversational generation in \sysname.}
\label{fig:overview}
\end{figure}

\sysname\ performs multi-talker speech to speech translation fully end-to-end, taking an entire source conversation as input and directly generating the translated speech, without separate diarization or separation stages. Given only the raw recording, it counts the number of speakers, predicts a speaker profile for each, and generates semantic tokens with speaker labels that serve as turn indicators within a single autoregressive process. As shown in Figure~\ref{fig:overview}, this yields a speaker-attributed representation: each discovered voice has its profile predicted once and assigned an index, and every turn carries its speaker's index, so recurring turns from the same speaker are bound to a consistent voice.

\paragraph{Problem formulation.} Let $x$ denote a complete, unsegmented source-language recording. Its latent conversational
structure can be described as:
\begin{equation}
\mathcal{C}_x = \left\{ \left( s_i, z_i, \tau_i^{\mathrm{start}}, \tau_i^{\mathrm{end}} \right) \right\}_{i=1}^{N},
\end{equation}
where $N$ is the number of conversational turns, $s_i$ is the source-language speech of turn $i$, $z_i \in \{1,\ldots,K\}$ is its speaker index, $K$ is the number of speakers, and $\tau_i^{\mathrm{start}}$ and $\tau_i^{\mathrm{end}}$ are its temporal boundaries.
Given only the unsegmented recording $x$, our goal is to generate target-language speech,
\begin{equation}
\hat{y} = \arg\max_{y} p_\theta(y \mid x),
\end{equation}
that preserves the semantic content, speaker attribution, and turn structure of the source conversation. 
At inference time, no speaker labels, turn boundaries, transcripts,  translations, or voice references are provided as input. 


\subsection{Speaker-Attributed Conversational Generation}
\label{sec:conversational_generation}



\paragraph{Output Representation.}
We use BiCodec~\citep{wang2025sparktts} to represent target speech, encoding speaker profile as global tokens and speech content as semantic tokens.
This codec design allows \sysname\ to predict a single, constant speaker profile for each speaker and reuse it across all of that speaker's turns, while generating different translated content for each turn.

As illustrated in Figure~\ref{fig:overview}, \sysname\ generates a single autoregressive token sequence conditioned on the entire source recording. It first predicts the speaker count and, depending on the decoding mode, may explicitly generate timestamped source-turn speaker labels and intermediate text. It then predicts global speaker tokens $g_k$ for each speaker $k$ as the speaker profile, followed by a speaker index $z_i$ and semantic tokens $u_i$ for each translated turn $i$. 
Each index is linked to the corresponding speaker's profile tokens, which the BiCodec decoder combines with the turn's semantic tokens to generate speech:
\begin{equation}
\label{eq:speaker_binding}
\hat r_i = D(g_{z_i},u_i).
\end{equation}
The shared index thus connects speaker attribution in the source conversation to voice-conditioned target speech generation.
End-to-end speaker counting and speaker-wise attractor prediction have been explored in prior diarization work~\citep{horiguchi2021eend}. However, to our knowledge, \sysname\ is the first to predict discrete global speaker tokens with a speech language model and use them to reconstruct speaker-attributed target speech.

\paragraph{Decoding modes.}
\label{sec:structured_representation}
We consider three decoding modes that share the same model architecture, target-speech representation, and speaker-binding mechanism but differ in the information generated, as shown in Figure~\ref{fig:overview}.  
In each mode, the output always includes global speaker-token sequences and semantic tokens with speaker labels. What differs is the information preceding this sequence:
(1) \textbf{CoM} contains the speaker count, a source transcript with speaker labels and timestamps, and a speaker-attributed target translation.
(2) \textbf{Direct+SD} contains the speaker count and timestamped source-turn speaker labels, but no transcript or translation.
(3) \textbf{Direct} contains only the speaker count.





\subsection{Model Architecture}
\label{sec:architecture}

We build \sysname\ on Qwen3-Omni-30B-A3B~\citep{qwen3omni2025}. Its audio-text pretraining provides a foundation for recovering linguistic content and acoustic cues from the source conversation. Qwen3-Omni can perform end-to-end S2ST for single speaker data using the predefined speaker voices. However, it cannot handle multi-talker end-to-end S2ST, nor can it perform S2ST in a zero-shot manner that preserves each source speaker's voice. Conversational translation requires additional reliable speaker attribution and turn boundaries, particularly under noise and overlapping speech. While Qwen3-Omni exhibits some speaker diarization capability, it is not strong enough to support multi-talker S2ST in our preliminary experiments. 

Building on Qwen3-Omni, \sysname\ enables multi-talker S2ST through three architectural components. First, we inherit and freeze its Audio Transformer (AUT) for audio encoding. This reuses its pretrained audio representations without additional training. Second, we adapt its MoE Thinker backbone through our speaker-attributed supervision. This trains the model to jointly recognize who speaks and what is said, producing speaker-conditioned translations across multiple talkers. Third, we extend the Thinker's shared vocabulary and output head with speaker indices, BiCodec global tokens, and BiCodec semantic tokens to replace the original multi-token prediction (MTP) module. 
Compared with the MTP design, this formulation improves generation efficiency by reducing the number of predicted frame-level tokens by approximately 75\%. More importantly, it introduces explicit speaker-change prediction, allowing \sysname\ to track turn transitions and maintain reliable speaker attribution under overlapping speech.



\subsection{Training Strategy}
\label{sec:training}


Our training strategy consists of two phases. In the first phase, we integrate the BiCodec tokens into the model's output generation through multi-task learning while preserving the model's original capabilities; and in the second phase, we train the multi-talker S2ST capability with different modes. 

\paragraph{Phase A: Output token integration.}
Since we have replaced the original multi-layer codec tokens with single-stream BiCodec tokens which are new to the base model, we train the model on a set of auxiliary tasks, such as ASR, machine translation, speech-to-text translation, text-to-speech generation, to integrate BiCodec's speaker and semantic tokens while preserving the backbone's translation, recognition and speaker-attribution capabilities.
The complete task set, training data, and sampling proportions are provided in Appendix~\ref{app:training-detail}. We examine the contribution of this phase in
Section~\ref{sec:phasea}.

\paragraph{Phase B: Conversational S2ST training.}



Starting from the Phase-A checkpoint, we train Phase B on the fully synthetic component of SODA-SoulX and subsequently adapt each mode on its semi-real component. We jointly train CoM and Direct+SD with auxiliary tasks; Direct mode is trained in a separate run using the same underlying conversations. Each mode is subsequently adapted on the same semi-real training set. Training details are provided in Appendix~\ref{app:training-detail}.


\section{SODA-SoulX: Speaker-Consistent Parallel Dataset}
\label{sec:dataset}


Training multi-talker S2ST requires paired source- and target-language conversations with aligned turn content and consistent speaker voices across languages, which existing corpora do not provide at scale. 
We therefore construct SODA-SoulX, a large-scale parallel conversational speech dataset with two complementary components: fully synthetic conversations provide supervision at scale, while semi-real conversations retain real source-side acoustics and speaker-interaction patterns for adaptation.
Figure~\ref{fig:datapipeline} in Appendix~\ref{app:sodasoulx} summarizes the construction pipeline. The complete construction procedures and data statistics are provided in Appendix~\ref{app:sodasoulx}.


\paragraph{Fully synthetic conversations.}
We begin with text dialogues in English between two participants from SODA~\citep{kim2022soda}, colloquialize and translate the whole dialogues into Chinese using Claude while preserving speaker labels and turn correspondence. 
We construct 6,108 Chinese voice entries by clustering utterances from WeNetSpeech4TTS~\citep{ma2024ws4tts} based on their speaker embeddings. For each voice entry, we then use UniSS~\citep{cheng2025uniss} to generate a voice-matched English reference, yielding a bilingual voice pool with consistent cross-lingual voice identities. 
For each dialogue, we assign one bilingual voice pair to each participant and use SoulX-Podcast~\citep{xie2025soulxpodcast}, a multi-talker TTS system, to render both language versions with natural conversational dynamics.
To better reflect real conversational conditions, we add noise and reverberation to source recordings in a training subset and simulate turn intervals and overlaps using timing statistics from real conversations. The paired target speech remains clean.
This process yields 1,171,614 two-speaker bilingual conversation pairs with consistent speaker identities across languages, totaling 25,976 hours of speech. Each pair provides speaker labels and timestamps at 10-ms resolution. 

\paragraph{Semi-real conversations.} 
We construct semi-real conversation pairs by collecting real source conversations from AMI~\citep{carletta2005ami}, ICSI~\citep{janin2003icsi}, RAMC~\citep{yang2022ramc}, and AliMeeting~\citep{yu2022m2met}, then translating their transcripts into the corresponding target-language with Claude.
Each semi-real pair retains the original recording on the source side, preserving its speaker-turn structure, pauses, overlapping speech and noise, while the translated transcript is rendered as a target-language conversation referencing the corresponding source speakers' voices translated by UniSS, as in the fully synthetic subset.
The two-speaker semi-real corpus contains 67,734 segments and approximately 310 hours of real source speech. 

\section{Experiments}
\label{sec:exp}


\subsection{Evaluation Setup}


\paragraph{Evaluation Data.}
We construct three two-talker evaluation sets: 1) \textbf{real-eval}, which consists of 400 non-overlapping, real conversations from RAMC~\citep{yang2022ramc}, AMI~\citep{carletta2005ami}, AliMeeting~\citep{yu2022m2met}, and ICSI~\citep{janin2003icsi}; 2) \textbf{overlap-eval}, which consists of 400 real conversations with an average overlap ratio of approximately 8\% from AMI, AliMeeting, and ICSI; and 3) \textbf{synth-eval}, which consists of 300 synthetic conversations from the full synthetic component of SODA-SoulX. 
Since human reference translations are unavailable, we use GPT-5.5 rather than Claude (used for training data) to generate evaluation references, reducing dependence on a single translation model. Human validation is reported in Appendix~\ref{app:translation_validation}. The target-side reference audio in each set is synthesized with SoulX from the Claude translations, and serves as the reference for speaker-similarity and audio-quality metrics rather than for translation scoring.

\paragraph{Baselines.}\label{sec:baselines}
We compare against three groups of systems (Table~\ref{tab:main-merged}), whose components are
listed in Table~\ref{tab:baseline_config} (Appendix~\ref{app:baselines}). All text-output systems
are voiced by CosyVoice3~\citep{du2025cosyvoice3}.

\textbf{(a) Turn-level translation.}
Each diarized turn is translated independently, either by a cascade with
pyannote~3.1~\citep{bredin2023pyannote} or SoulX-Transcriber~\citep{dai2026soulxtranscriber}
followed by NLLB~\citep{nllb2022}, or by a single-speaker model
(SeamlessM4T~\citep{seamlessm4t2023} or UniSS~\citep{cheng2025uniss}).
\textbf{(b) Conversation-level translation, zero-shot.}
\emph{Conv-Cascade} replaces NLLB with zero-shot Qwen3-Omni, which translates all turns of a
conversation in one pass, and uses pyannote~3.1 (P3.1) or Community-1 (C1) for diarization, the
latter optionally given the true speaker count ($\dagger$). We also evaluate zero-shot
Qwen3-Omni directly as S2TT.
\textbf{(c) In-domain fine-tuning.}
To separate the end-to-end design from in-domain adaptation, we LoRA-fine-tune Qwen3-Omni with
the same data and recipe as \sysname\ in three roles of increasing scope: the MT of
Conv-Cascade$_{\text{C1}}^{\dagger}$ (+MT$_{\text{FT}}$), additionally a joint diarization and
ASR front end (Qwen3-Omni$_{\text{SD-ASR}}$+MT$_{\text{FT}}$), and a single model that outputs
speaker-attributed transcripts and translations (Qwen3-Omni$_{\text{FT}}$+TTS). The latter shares COMUS's backbone and in-domain adaptation data but generates speaker-attributed text followed by separate speech synthesis.


\paragraph{Evaluation metrics.}
Our evaluation metrics primarily assess speaker-attributed translation quality, and speech naturalness of the translated target speech.
We transcribe the target conversation using Whisper~\citep{radford2022whisper}/Paraformer~\citep{gao2022paraformer} for English and Chinese respectively, and compute speaker-agnostic ASR-BLEU (\textbf{SAgASR-BLEU}) and speaker-attributed ASR-BLEU (\textbf{SAtASR-BLEU})~\citep{MuYang2024Diarist} which was originally inspired by \cite{watanabe2020chime6}, against reference translation to measure conversational translation quality and intelligibility. 
In CoM decoding mode, which outputs translated text as an intermediate result, we additionally report speaker agnostic BLEU (\textbf{SAgBLEU}), speaker-attributed BLEU (\textbf{SAtBLEU}) and \textbf{conversation-level MQM (conv-MQM)} to assess translation quality from the text output. 
Based on GEMBA-MQM~\citep{kocmi2023gembamqm}, Conv-MQM evaluates the complete conversation, with scores closer to zero indicating better quality.
We report source-side diarization error rate (DER) to evaluate the recovery of speaker labels and turn boundaries, but only for systems producing time-aligned speaker attribution. Finally, we report UTMOS~\citep{saeki2022utmos} for acoustic quality and speaker similarity
for voice preservation.

Full baseline configurations and detailed setup for Conv-MQM
are provided in Appendix~\ref{app:experimental-details}; scaling from 1 to 4 talkers, analysis of conversation lengths, and other additional experiment results can be found in Appendix~\ref{app:additional-results}.

\begin{table}[t]
\centering
\newcommand{\hd}[2]{\begin{tabular}[b]{@{}c@{}}#1\\#2\end{tabular}}
\newcommand{\pairw}[3]{\makebox[\widthof{#1}][r]{#2}\,$|$\,\makebox[\widthof{#1}][l]{#3}}
\newcommand{\pB}[2]{\pairw{00.0}{#1}{#2}}       
\newcommand{\pM}[2]{\pairw{$-00.0$}{#1}{#2}}    
\newcommand{\pS}[2]{\pairw{0.00}{#1}{#2}}      
\caption{
Objective results on real-eval.
\textsc{SS-S2ST}: single-speaker S2ST;
\textsc{MS-S2TT}: multi-speaker speech-to-text translation (+TTS: voiced by CosyVoice3);
\textsc{MS-S2ST}: multi-speaker S2ST model.
$^\dagger$Diarizer given the true speaker count.
}
\label{tab:main-merged}
\small
\setlength{\tabcolsep}{1.8pt}
\renewcommand{\arraystretch}{1.1}
\begin{tabular}{@{}l>{\footnotesize}l cccccc@{}}
\toprule
& & \multicolumn{3}{c}{\textbf{Translation Quality}} & \multicolumn{2}{c}{\textbf{Speech}} & \textbf{Source} \\
\cmidrule(lr){3-5} \cmidrule(lr){6-7} \cmidrule(lr){8-8}
\textbf{System} & \textbf{Arch.}
& \hd{SAt-}{BLEU $\uparrow$} & \hd{SAtASR-}{BLEU $\uparrow$} & \hd{conv-}{MQM $\uparrow$} & UTMOS $\uparrow$ & SIM $\uparrow$ & DER $\downarrow$ \\
\midrule
\multicolumn{8}{@{}l}{\textbf{(a) Turn-level translation, zero-shot}} \\
Pure Cascade & Cascade
  & \pB{13.3}{6.5} & \pB{14.7}{6.5} & \pM{$-17.4$}{$-37.7$} & \pB{3.15}{3.67} & \pS{0.82}{0.84} & \pB{28.1}{19.2} \\
SoulX-Transcriber & Cascade
  & \pB{16.5}{8.3} & \pB{16.3}{7.9} & \pM{$-17.5$}{$-29.3$} & \pB{3.14}{3.65} & \pS{\textbf{0.83}}{0.86} & \pB{19.7}{10.5} \\
Seamless S2TT+TTS & Cascade
  & \pB{9.8}{7.0} & \pB{8.7}{6.6} & \pM{$-26.0$}{$-31.3$} & \pB{3.03}{3.69} & \pS{0.82}{0.85} & \pB{28.1}{19.2} \\
Seamless S2ST & \textsc{SS-S2ST}
  & \pB{10.9}{7.1} & \pB{9.4}{6.5} & \pM{$-25.5$}{$-29.9$} & \pB{2.53}{3.67} & -- & \pB{28.1}{19.2} \\
SD+UniSS & \textsc{SS-S2ST}
  & \pB{13.8}{10.8} & \pB{12.1}{9.1} & \pM{$-21.6$}{$-21.0$} & \pB{2.83}{3.21} & \pS{0.82}{\textbf{0.90}} & \pB{28.1}{19.2} \\
\midrule
\multicolumn{8}{@{}l}{\textbf{(b) Conversation-level translation, zero-shot}} \\
Conv-Cascade$_{\text{P3.1}}$ & Cascade
  & \pB{20.7}{16.2} & \pB{22.1}{14.8} & \pM{$-10.5$}{$-10.7$} & \pB{3.04}{3.65} & \pS{0.82}{0.85} & \pB{28.1}{19.2} \\
Conv-Cascade$_{\text{C1}}$ & Cascade
  & \pB{18.7}{14.5} & \pB{19.9}{13.3} & \pM{$-10.8$}{$-11.5$} & \pB{3.05}{3.64} & \pS{\textbf{0.83}}{0.85} & \pB{30.3}{23.7} \\
Conv-Cascade$_{\text{C1}}^{\dagger}$ & Cascade
  & \pB{21.7}{16.9} & \pB{22.5}{15.1} & \pM{$-11.3$}{$-11.8$} & \pB{3.08}{3.58} & \pS{\textbf{0.83}}{0.86} & \pB{27.0}{18.5} \\
Qwen3-Omni & \textsc{MS-S2TT}
  & \pB{23.6}{19.1} & -- & \pM{$-7.9$}{$-6.9$} & -- & -- & \pB{31.2}{26.3} \\
\midrule
\multicolumn{8}{@{}l}{\textbf{(c) Conversation-level translation, in-domain fine-tuned}} \\
Conv-Cascade$_{\text{C1}}^{\dagger}$+MT$_{\text{FT}}$ & Cascade
  & \pB{27.9}{22.6} & \pB{28.4}{20.3} & \pM{$-10.5$}{$-9.8$} & \pB{3.00}{3.49} & \pS{\textbf{0.83}}{0.85} & \pB{27.0}{18.5} \\
Qwen3-Omni$_{\text{SD-ASR}}$+MT$_{\text{FT}}$ & Cascade
  & \pB{37.6}{\textbf{27.5}} & \pB{35.4}{\textbf{23.0}} & \pM{$-4.3$}{{\boldmath$-3.7$}} & \pB{2.85}{3.48} & \pS{0.82}{0.86} & \pB{\textbf{7.1}}{\textbf{4.1}} \\
Qwen3-Omni$_{\text{FT}}$+TTS & \textsc{MS-S2TT}
  & \pB{\textbf{38.3}}{27.1} & \pB{\textbf{35.9}}{22.9} & \pM{{\boldmath$-4.1$}}{{\boldmath$-3.7$}} & \pB{2.92}{3.53} & \pS{\textbf{0.83}}{0.85} & \pB{8.3}{4.8} \\
\rowcolor{gray!12}
\textbf{\sysname} (ours) & \textbf{\textsc{MS-S2ST}}
  & \pB{34.9}{24.3} & \pB{31.9}{20.4} & \pM{$-7.7$}{$-6.4$} & \pB{\textbf{3.38}}{\textbf{3.79}} & \pS{0.82}{0.89} & \pB{9.3}{\textbf{4.1}} \\
\bottomrule
\end{tabular}
\end{table}

\subsection{Main Results on Real Conversations}
\label{sec:realresults}

Table~\ref{tab:main-merged} reports the main results on the real-eval set with CoM decoding,
covering translation quality, target-speech quality and source-side speaker diarization.
Each cell reports \textbf{EN$\rightarrow$ZH~$|$~ZH$\rightarrow$EN}.
Systems are grouped by whether translation sees each turn or the whole conversation, and by
whether they are fine-tuned on in-domain conversations (\S\ref{sec:baselines}).
Zero-shot Qwen3-Omni is evaluated as S2TT only and produces no speech.
Per-corpus DER results can be found in Table~\ref{tab:der-per-corpus} in the Appendix.

\sysname\ is the only system that translates multi-speaker audio directly into multi-speaker
speech with a single model, without separate diarization, ASR, MT or TTS components.
It achieves the best speech quality in both directions and speaker similarity on par with the
strongest voice-preserving baselines. Its DER (9.3~$|$~4.1) is less than half that of every system using a dedicated diarizer,
even though these diarizers were trained on real meeting data and one is given the true
number of speakers. Its translation quality exceeds that of all zero-shot systems and of the fine-tuned
cascade with a separate diarizer, and its SAtBLEU is within about 3 points of the two strongest
systems, which share its backbone and data but rely on a separate TTS model for speech.

\paragraph{Conversational context.}
Replacing per-turn NLLB with zero-shot Qwen3-Omni translating the whole conversation
(Conv-Cascade$_{\text{P3.1}}$) raises SAtBLEU from 13.3 to 20.7 for EN$\rightarrow$ZH and from
6.5 to 16.2 for ZH$\rightarrow$EN, and improves conv-MQM from $-17.4$ to $-10.5$ and from
$-37.7$ to $-10.7$. Both systems use the same diarizer, so this gain comes from translation alone.
Because SAtBLEU also penalizes speaker-attributed errors, the diarizer matters as well: giving the C1
diarizer the true number of speakers (Conv-Cascade$_{\text{C1}}^{\dagger}$) lowers DER from
30.3~$|$~23.7 to 27.0~$|$~18.5 and raises SAtBLEU from 18.7~$|$~14.5 to 21.7~$|$~16.9, although
conv-MQM does not improve.

\paragraph{In-domain adaptation.}
Group~(c) adapts Conv-Cascade$_{\text{C1}}^{\dagger}$ one component at a time, using the same
backbone, data and LoRA recipe as \sysname. Fine-tuning its MT raises SAtBLEU to 27.9~$|$~22.6.
Also replacing its diarizer and ASR with a fine-tuned Qwen3-Omni$_{\text{SD-ASR}}$ reaches
37.6~$|$~27.5 SAtBLEU, $-4.3$~$|$~$-3.7$ conv-MQM and 7.1~$|$~4.1 DER, improving both
translation and attribution.
Low DER requires both joint modelling and in-domain fine-tuning: zero-shot Qwen3-Omni, which
also diarizes jointly with transcription, has the highest DER (31.2~$|$~26.3), while pyannote~3.1,
though trained on AMI and AliMeeting\footnote{\url{https://huggingface.co/pyannote/segmentation-3.0}},
remains far behind on these corpora (Table~\ref{tab:der-per-corpus}).

\paragraph{End-to-end modelling.}
The fully adapted cascade (Qwen3-Omni$_{\text{SD-ASR}}$+MT$_{\text{FT}}$) is statistically tied
with the single-pass Qwen3-Omni$_{\text{FT}}$+TTS on every translation metric (all paired 95\%
CIs include zero), so translating jointly with diarization and transcription incurs no significant cost in
translation quality. It does affect diarization: the cascade's SD-ASR model, which does not
translate, achieves 14.5\%~$|$~14.6\% lower relative DER (7.1~$|$~4.1 vs.\ 8.3~$|$~4.8).
Both systems output text and synthesize speech with CosyVoice3, whereas \sysname\ produces speech
directly within the same model. \sysname\ scores about 3 SAtBLEU lower than these two systems
(2.7--3.4~$|$~2.8--3.2, depending on the system compared), with a similar gap in conv-MQM.
This gap is concentrated on long conversations (\S\ref{sec:discussion}).
Nevertheless, \sysname\ outperforms the fine-tuned cascade with a dedicated diarizer
(Conv-Cascade$_{\text{C1}}^{\dagger}$+MT$_{\text{FT}}$) by 7.0~$|$~1.7 SAtBLEU and
2.8~$|$~3.4 conv-MQM, and reduces its DER by 65.6\%~$|$~77.8\% relative, although that diarizer
is given the true speaker count.
Compared with Qwen3-Omni$_{\text{FT}}$, \sysname\ reduces DER by 14.6\% relative for
ZH$\rightarrow$EN, matching the best system (4.1), but its DER is 12.0\% higher for
EN$\rightarrow$ZH. Per corpus, it achieves lower DER on AMI, RAMC and AliMeeting but not ICSI.

\paragraph{Speech quality and identity preservation.}
\sysname\ achieves the highest UTMOS in both directions (3.38~$|$~3.79).
Its speaker similarity (0.82~$|$~0.89) is within 0.01 of the best baseline, although, unlike
other systems, it takes no voice prompts from segmented source audio and instead predicts an
indexed voice representation for each speaker from the whole conversation.

\paragraph{Scaling with the number of speakers.}
Additional evaluations across one to four speakers show that \sysname\ maintains competitive
single-speaker S2ST performance and extends to three- and four-speaker conversations, although
speaker attribution degrades as the number of speakers increases, particularly for four-speaker
inputs (Appendix~\ref{sec:speaker_scaling}).

\begin{table}[t]
\centering
\caption{Results on conversations with overlapping speech (overlap-eval).}
\label{tab:overlap}
\setlength{\tabcolsep}{6pt}
\footnotesize
\begin{tabular}{lcccc}
\toprule
\textbf{System} & \textbf{SAgBLEU} $\uparrow$ & \textbf{SAtBLEU} $\uparrow$ & \textbf{DER} $\downarrow$  & \textbf{SIM} $\uparrow$ \\
\midrule
UniSS + SepFormer            & 13.2\,$|$\,12.6 & 10.7\,$|$\,11.4 & 30.9\,$|$\,18.4 & 0.746\,$|$\,\textbf{0.841} \\
SoulX-Trans + NLLB & 15.3\,$|$\,7.8  & 12.3\,$|$\,8.6  & 29.5\,$|$\,19.2 & --\,$|$\,-- \\
Qwen3-Omni            & 26.5\,$|$\,21.2 & 20.6\,$|$\,19.0 & 43.3\,$|$\,36.8 & --\,$|$\,-- \\
\midrule
\multicolumn{5}{@{}l}{\textit{+ fine-tuned on real overlapping speech}} \\
Qwen3-Omni$_{\text{FT}}$     & \textbf{37.3}\,$|$\,\textbf{29.5} & \textbf{34.4}\,$|$\,\textbf{29.9} & \textbf{16.4}\,$|$\,3.5 & --\,$|$\,-- \\
\textbf{\sysname{}}          & 34.6\,$|$\,26.1 & 31.6\,$|$\,27.1 & 16.7\,$|$\,\textbf{3.3} & \textbf{0.759}\,$|$\,0.827 \\
\bottomrule
\end{tabular}
\end{table}

\subsection{Robustness to Noisy and Overlapping Speech}
\label{sec:robustness}
Real multi-talker recordings frequently contain overlapping speech, background noise, and competing speakers. We evaluate \sysname\ on the \textbf{overlap-eval set} for overlapping speech, and augment the \textbf{real-eval set} with ambient noise from the DNS Challenge~\citep{reddy2020dns} and competing speakers from AISHELL-3~\citep{shi2021aishell3} (ZH) / VoxCeleb2~\citep{chung2018voxceleb2} (EN) to test noise robustness.

\paragraph{Overlapping speech.}
We equip SD+UniSS with a SepFormer~\citep{subakan2021sepformer} front end that separates
overlapping speech before diarization and translation. Without any separation stage, \sysname\
reaches 31.6~$|$~27.1 SAtBLEU, compared with 10.7~$|$~11.4, and reduces DER by
46.0\%~$|$~82.1\% relative (Table~\ref{tab:overlap}). The text-output Qwen3-Omni$_{\text{FT}}$
scores about 3 SAtBLEU higher with comparable DER, while \sysname\ also generates speech with
speaker similarity on par with UniSS+SepFormer.

\begin{figure}[t]
\centering
\includegraphics[width=0.7\linewidth]{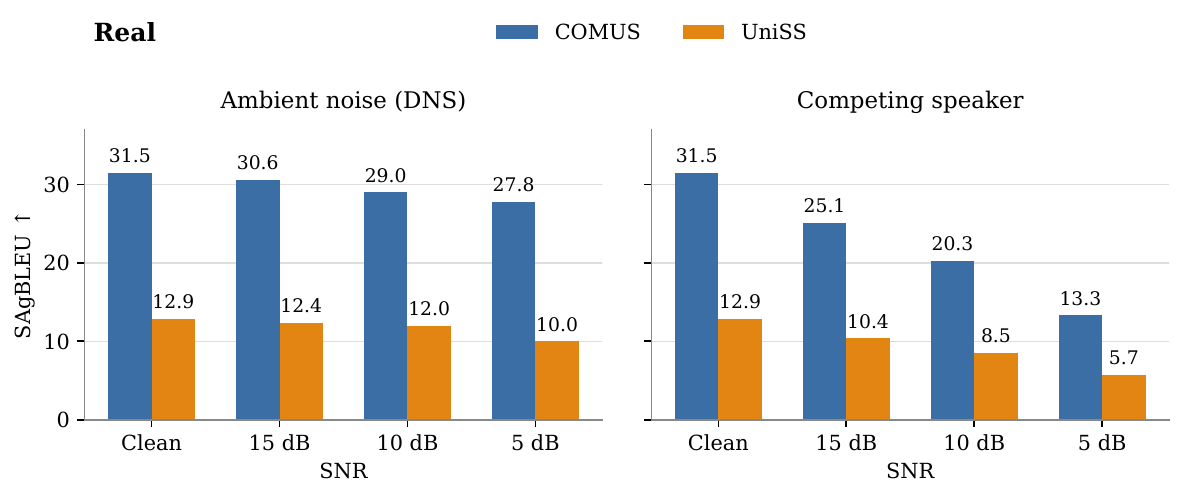}
\caption{Average SAgBLEU over the two translation directions on
real-eval under clean conditions and added ambient noise or
competing speech.}
\label{fig:noise_real}
\end{figure}

\paragraph{Ambient noise and competing speakers.}
We further evaluate performance under added ambient noise and competing speech at controlled SNRs. Figure~\ref{fig:noise_real} reports SAgBLEU averaged over both directions. Competing speech is especially challenging, as it introduces linguistic content absent from the reference, and we include it as a stress test. Although both systems degrade, \sysname\ maintains higher translation quality at every SNR. 

\subsection{Ablation Studies}
\label{sec:ablation}

\subsubsection{Effect of decoding modes.}
\label{sec:intermediate_structure}


Table 3 (a) compares the three decoding modes from Section~\ref{sec:structured_representation}: CoM, Direct+SD, and Direct generation. All three modes use the same backbone, target-speech representation, and speaker-binding mechanism, but are trained with mode-specific output structures and optimization schedules. Each cell reports EN$\rightarrow$ZH $|$ ZH$\rightarrow$EN. DER is unavailable for Direct because it does not predict timestamps.

The results show that the performance gap between CoM mode and Direct mode is smaller in synthetic evaluations than on real conversation data.
This pattern suggests that intermediate transcripts and translations
provide a useful generation scaffold under limited real-domain
adaptation, although the comparison also reflects the mode-specific
training configurations. Under the evaluated configurations, Direct+SD performs similarly to Direct, suggesting that the explicit speaker-turn scaffold alone provides limited additional guidance.

Speaker similarity varies little among CoM, Direct+SD, and Direct, indicating that the benefit of
intermediate text has little effect on speaker profile prediction.




\begin{table}[t]
\centering
\caption{
Decoding-mode comparison and Phase-A ablation.
}
\label{tab:ablation}
\vspace{2pt}
\begin{minipage}[t]{0.60\linewidth}
\vspace{0pt}
\centering
\textbf{(a) Decoding modes comparison.}\\[3pt]
\footnotesize
\setlength{\tabcolsep}{3pt}
\begin{tabular}{lccc}
\toprule
\textbf{Mode} &
\textbf{SAgASR-BLEU} $\uparrow$ &
\textbf{DER (\%)} $\downarrow$&
\textbf{SIM} $\uparrow$ \\
\midrule
\multicolumn{4}{l}{\emph{Real conversations}}\\
CoM
& \textbf{33.68 $|$ 21.54}
& \textbf{9.3 $|$ 4.1}
& 0.821 $|$ 0.893 \\
Direct+SD
& 22.40 $|$ 8.66
& 14.5 $|$ 14.0
& 0.827 $|$ 0.895 \\
Direct
& 21.34 $|$ 9.12
& --
& \textbf{0.828 $|$ 0.898} \\
\midrule
\multicolumn{4}{l}{\emph{Synthetic conversations}}\\
CoM
& \textbf{50.20 $|$ 42.50}
& \textbf{1.2 $|$ 1.1}
& 0.887 $|$ 0.892 \\
Direct+SD
& 42.20 $|$ 36.83
& 2.1 $|$ 3.5
& \textbf{0.889} $|$ 0.891 \\
Direct
& 43.62 $|$ 37.81
& --
& 0.887 $|$ \textbf{0.893} \\
\bottomrule
\end{tabular}
\end{minipage}
\hfill
\begin{minipage}[t]{0.38\linewidth}
\vspace{0pt}
\centering
\textbf{(b) Ablation of Phase-A}\\[3pt]
\footnotesize
\setlength{\tabcolsep}{3pt}
\begin{tabular}{lcc}
\toprule
\textbf{Data} &
\textbf{w/ A} &
\textbf{w/o A} \\
\midrule
Synthetic
& \textbf{43.62 $|$ 37.81}
& 33.75 $|$ 25.41 \\
Real
& \textbf{21.34 $|$ 9.12}
& 7.90 $|$ 1.99 \\
\bottomrule
\end{tabular}

\vspace{2pt}
{\scriptsize SAgASR-BLEU is reported in Panel (b).}
\end{minipage}
\end{table}

\subsubsection{Analysis of Phase A}
\label{sec:phasea}
We next examine the effect of Phase~A training for conversational S2ST. 
In a separate CoM-only ablation on synthetic conversations, adding Phase~A yields small SAgASR-BLEU gains, from $48.34 | 41.31$ to $49.76 | 41.88$ in two translation directions, respectively. 
On the other hand, 
Table 3 (b) reports the generated results of Direct mode with and
without Phase-A training. Unlike CoM mode, Direct mode depends heavily on Phase~A.
SAgASR-BLEU improves from $33.75\,|\,25.41$ to $43.62\,|\,37.81$ on synthetic
conversations and from $7.90\,|\,1.99$ to $21.34\,|\,9.12$ on real conversations. Although both modes jointly model speech understanding,
translation, speaker profile prediction, and speech-token generation,
CoM mode emits explicit intermediate transcripts and translations, whereas Direct omits them and generates speech tokens directly. 
Phase A provides this missing supervision during training, enabling the model to learn explicit component mappings and later invoke them implicitly under Direct decoding.




\subsection{Subjective Evaluation}

Table~\ref{tab:subjective} shows the ratings of 18 bilingual listeners for 20 real two-speaker
conversations (10 per direction, 10--35\,s long, covering 70\% of real-eval conversations) from
each of the four systems. They rated speaker similarity, prosody similarity, conversational
naturalness, translation quality and overall quality on a 1--5 scale, and judged whether each
output preserves the speaker-turn structure. Each baseline is compared with \sysname\ using
paired Wilcoxon signed-rank tests (exact McNemar for speaker-turn accuracy) with Holm correction
and 95\% bootstrap confidence intervals (Appendix~\ref{app:listening}).

\sysname\ significantly outperforms Conv-Cascade$_{\text{C1}}^{\dagger}$ and SD+UniSS on all six
measures, roughly doubling speaker-turn accuracy (0.92 vs.\ 0.44--0.45) and raising overall
quality from 2.41--2.63 to 3.52. It is statistically tied with Qwen3-Omni$_{\text{FT}}$+TTS
(differences of at most 0.08), with slightly higher ratings on the three speaker-related
measures.

\begin{table*}[t]
\centering
\caption{Subjective evaluation results. Per-direction results are in Table~\ref{tab:subjective-dir}.}
\label{tab:subjective}
\small
\setlength{\tabcolsep}{5pt}
\begin{tabular}{@{}lcccccc@{}}
\toprule
\textbf{System}
& \begin{tabular}[b]{@{}c@{}}\textbf{Spk.-Turn}\\\textbf{Acc.} $\uparrow$\end{tabular}
& \begin{tabular}[b]{@{}c@{}}\textbf{Spk.}\\\textbf{Sim.} $\uparrow$\end{tabular}
& \begin{tabular}[b]{@{}c@{}}\textbf{Pros.}\\\textbf{Sim.} $\uparrow$\end{tabular}
& \begin{tabular}[b]{@{}c@{}}\textbf{Conv.}\\\textbf{Nat.} $\uparrow$\end{tabular}
& \begin{tabular}[b]{@{}c@{}}\textbf{Trans.}\\\textbf{Qual.} $\uparrow$\end{tabular}
& \begin{tabular}[b]{@{}c@{}}\textbf{Overall}\\\textbf{Quality} $\uparrow$\end{tabular}
\\
\midrule
Conv-Cascade$_{\text{C1}}^{\dagger}$
& $0.44^{*}$
& $2.89^{*}$
& $2.67^{*}$
& $2.78^{*}$
& $2.84^{*}$
& $2.63^{*}$
\\
SD+UniSS
& $0.45^{*}$
& $3.04^{*}$
& $2.70^{*}$
& $2.59^{*}$
& $2.56^{*}$
& $2.41^{*}$
\\
Qwen3-Omni$_{\text{FT}}$+TTS
& $0.91$
& $3.42$
& $3.37$
& $\mathbf{3.55}$
& $\mathbf{3.73}$
& $\mathbf{3.55}$
\\
\textbf{\sysname}
& $\mathbf{0.92}$
& $\mathbf{3.49}$
& $\mathbf{3.45}$
& $3.50$
& $3.72$
& $3.52$
\\
\bottomrule
\end{tabular}
\end{table*}

\section{Discussion}
\label{sec:discussion}


On short conversations, \sysname\ achieves translation quality comparable to the strongest text-output baseline, Qwen3-Omni$_{\text{FT}}$+TTS, but the gap increases with conversation length (Appendix~\ref{app:limitation}). We hypothesize that jointly generating text and speech introduces additional learning and generation burdens, as speech tokens dominate the output sequence and long sequences occasionally leave turns unspoken. More compact speech codecs and better text--speech training balance may help mitigate these limitations. While \sysname\ still trails our strongest baseline in objective translation metrics, both systems outperform conventional cascades with separately modeled components, suggesting the benefits of joint speaker-aware modeling. Given the limitations of predominantly synthetic training targets, future work will investigate cross-turn speaker consistency, prosody, emotion, and natural pauses, with particular emphasis on isochrony, which requires jointly coordinating translation choices and speech duration.

\section{Conclusion}
\label{sec:disc}

We present \sysname, an end-to-end multi-talker S2ST framework that translates conversations into
target-language speech while preserving each source speaker's voice, without external diarization
or separation. In a single autoregressive pass, it predicts a reusable speaker profile for each discovered
speaker and speaker-labeled semantic tokens for each translated turn, bound by shared speaker
indices. Trained on SODA-SoulX, which combines large-scale synthetic and semi-real conversations,
\sysname\ outperforms most cascaded and hybrid baselines in translation quality, voice preservation and
naturalness, including on noisy and overlapping speech, and is rated on par with a text-output
system built on the same backbone while producing more natural speech.

\subsection*{AI use statement}

In this work, we used generative AI tools to assist with literature search, language editing of portions of the manuscript, partial code implementation, and experiment setup and execution. We also used large language models in constructing the training and evaluation data, as described in Section~\ref{sec:dataset}. The research problem, proposed method, experimental design, analysis, and conclusions were developed and determined by the authors.

All AI-assisted work was reviewed by the authors. We manually verified the relevance and accuracy of identified literature and independently checked the cited sources. AI-assisted text was reviewed, revised, and proofread by the authors. AI-assisted code was inspected and tested for correctness, and the resulting experiments and outputs were manually validated. We take responsibility for the final content of this work, including all text, claims, code, data, and other artifacts produced with the assistance of generative AI.

\subsection*{Ethics statement}

Our data construction process uses voice references to synthesize speaker-consistent cross-lingual conversations. This capability may raise concerns related to unauthorized voice imitation or impersonation. The constructed voice clusters represent acoustically similar voices rather than verified physical identities, and the resulting data and models are intended solely for research on conversational speech translation. We follow the applicable terms of the source corpora and do not release derived speech data when redistribution is restricted. The listening evaluation uses anonymized system outputs and reports no personally identifying information.


\subsection*{Reproducibility statement}


Appendix~A describes the model configuration, output representation, training tasks, optimization settings, and mode-specific training procedure. Appendix~B provides the complete data-construction pipeline, filtering criteria, augmentation settings, and corpus statistics. Appendices~C--E document the baseline configurations, evaluation metrics, additional results, and listening-test protocol. Because of redistribution restrictions and voice-privacy considerations, the derived speech data cannot be publicly released; however, we will release the code used to construct the SODA-SoulX text data, together with the translated transcripts for the synthetic, AMI, and ICSI evaluation sets.



\bibliography{references}
\bibliographystyle{iclr2027_conference}

\appendix
\appendix

\section{Model and Training Details}
\label{app:training-detail}

\subsection{Model and Vocabulary Configuration}
\label{app:model_configuration}

We build \sysname{} on the Qwen3-Omni-30B-A3B Thinker. The audio encoder and aligner remain frozen throughout training. We extend the Thinker vocabulary with 4,096 BiCodec global-token entries, 8,192 semantic-token entries, and the required boundary and language-control tokens. Its input embedding and output prediction head are resized accordingly, allowing text, speaker indices, global tokens, and semantic tokens to be serialized in a shared autoregressive vocabulary. The vocabulary size increases from 151,676 to 163,976.

BiCodec represents each speaker voice with 32 global tokens and represents turn-specific speech content with a semantic-token stream at 50\,Hz. BiCodec is used only on the output side. The input conversation is processed by the pretrained Qwen3-Omni audio front end.

In CoM, the plan gives the speaker count, a time-stamped source transcript with speaker labels, and a speaker-attributed target translation. Direct+SD keeps the speaker count and time-stamped speaker labels without intermediate text. Direct retains only the speaker count in its plan. In each mode, global tokens are generated once per speaker and reused across that speaker's turns; semantic tokens are generated per target turn. Speaker indices (S1, S2, etc.) follow their order of first occurrence in the source conversation. A CoM-mode output example with placeholders is shown below.

\begin{small}
\begin{verbatim}
(2 speakers detected)
[0:00--1.80] S1: <EN transcription 1>
[2.03--3.40] S2: <EN transcription 2>
[0:00--1.80] S1: <ZH translation 1>
[2.03--3.40] S2: <ZH translation 2>
S1: <global speaker tokens>
S2: <global speaker tokens>
S1: <semantic tokens>
S2: <semantic tokens>
\end{verbatim}
\end{small}

\subsection{Phase-A Component Grounding}

Phase~A grounds the newly introduced global and semantic speech tokens while maintaining the pretrained model's speech-understanding and translation capabilities. Table~\ref{tab:phaseA_tasks} summarizes the six auxiliary tasks. Tasks T1--T3 establish mappings from speech and text to the new speech-token representations, while T4--T6 retain text translation, speaker-attributed speech recognition, and speech-to-text translation.

\begin{table*}[t]
\centering
\caption{Phase-A component grounding tasks, data sources, and sampling proportions.}
\label{tab:phaseA_tasks}
\setlength{\tabcolsep}{4pt}
\resizebox{\textwidth}{!}{%
\begin{tabular}{llllr}
\toprule
\textbf{Task} & \textbf{Input $\rightarrow$ Output} & \textbf{Role} & \textbf{Data source} & \textbf{Share} \\
\midrule
T1 & Speech $\rightarrow$ semantic tokens & Speech-to-semantic alignment & Emilia~\citep{he2024emilia}; SODA-SoulX & 14\% \\
T2 & Speech $\rightarrow$ global tokens & Speaker-voice prediction & Emilia; SODA-SoulX & 16\% \\
T3 & Text $\rightarrow$ semantic tokens & Text-to-speech-token alignment & Emilia; SODA-SoulX & 40\% \\
T4 & Source text $\rightarrow$ target text & Text translation & SODA-SoulX; OpenSubtitles~\citep{lison2016opensubtitle} & 11\% \\
T5 & Speech $\rightarrow$ speaker-attributed transcript & Recognition and attribution & SODA-SoulX; CoVoST-2~\citep{wang2020covost2} & 8\% \\
T6 & Source speech $\rightarrow$ target text & Translation and attribution & SODA-SoulX; CoVoST-2 & 11\% \\
\bottomrule
\end{tabular}%
}
\end{table*}

Phase~A uses a mixture of Emilia~\citep{he2024emilia}, CoVoST-2~\citep{wang2020covost2}, OpenSubtitles~\citep{lison2016opensubtitle}, and SODA-SoulX examples. The final mixture contains approximately 20.81 million training instances.

\subsection{Phase-B Conversational Training}

We jointly train the CoM and Direct+SD modes with auxiliary tasks on the fully synthetic component of SODA-SoulX. Table~\ref{tab:stagebmix} shows how the task mixture changes over three stages. We use the Stage-1 checkpoint for CoM and the Stage-3 checkpoint for Direct+SD. Direct is trained separately from the same Phase~A checkpoint using the same 1.274M examples used for Stage-1 CoM training, without auxiliary tasks.

\begin{table*}[t]
\centering
\caption{Three stages of the joint Phase-B run. Each speech-task cell reports
the number of materialized examples in millions, followed by its share among
speech tasks in parentheses. Text MT is excluded when computing these shares.
Direct is trained in a separate run.}
\label{tab:stagebmix}
\small
\setlength{\tabcolsep}{6pt}
\resizebox{\textwidth}{!}{%
\begin{tabular}{lcccccc}
\toprule
\textbf{Stage}
& \textbf{CoM}
& \textbf{CoM w/ ASR}
& \textbf{Direct+SD}
& \textbf{Text MT}
& \textbf{Total}
& \textbf{Selected for} \\
\midrule
Stage 1
& 1.274 (70\%)
& 0.362 (20\%)
& 0.180 (10\%)
& 0.269
& 2.087
& CoM \\
Stage 2
& 0.188 (30\%)
& 0.313 (50\%)
& 0.125 (20\%)
& 0.313
& 0.938
& -- \\
Stage 3
& 0.036 (10\%)
& 0.036 (10\%)
& 0.290 (80\%)
& 0.181
& 0.543
& Direct+SD \\
\bottomrule
\end{tabular}%
}
\end{table*}


We adapt each selected mode checkpoint on the same semi-real conversations (Appendix~\ref{app:semireal}) using mode-specific LoRA~\citep{hu2022lora}. The source recordings retain natural noise, pauses, speaker changes, and overlap. The audio encoder and aligner remain frozen.

\subsection{Optimization Parameters}
\label{app:hparams}

Phase~A and Phase~B fully fine-tune the Thinker using Megatron-Core~\citep{liu2025moeparallelfolding}. We use a global batch size of 128, a peak learning rate of $10^{-5}$, and cosine decay. Phase~A is trained for approximately 140K steps. The joint Phase-B run is trained for 30K steps; we select the 18K-step checkpoint for CoM and the 30K-step checkpoint for Direct+SD. Training uses H200 and H100 GPUs.

Real-conversation adaptation uses LoRA with rank 128, $\alpha=256$, a learning rate of $3\times10^{-5}$, and a maximum sequence length of 8,192. Adaptation runs for approximately two epochs on A100 nodes. No additional acoustic augmentation is applied to the semi-real recordings.

\section{SODA-SoulX Construction Details}
\label{app:sodasoulx}

\begin{figure}[t]
\begin{center}
\includegraphics[width=\linewidth]{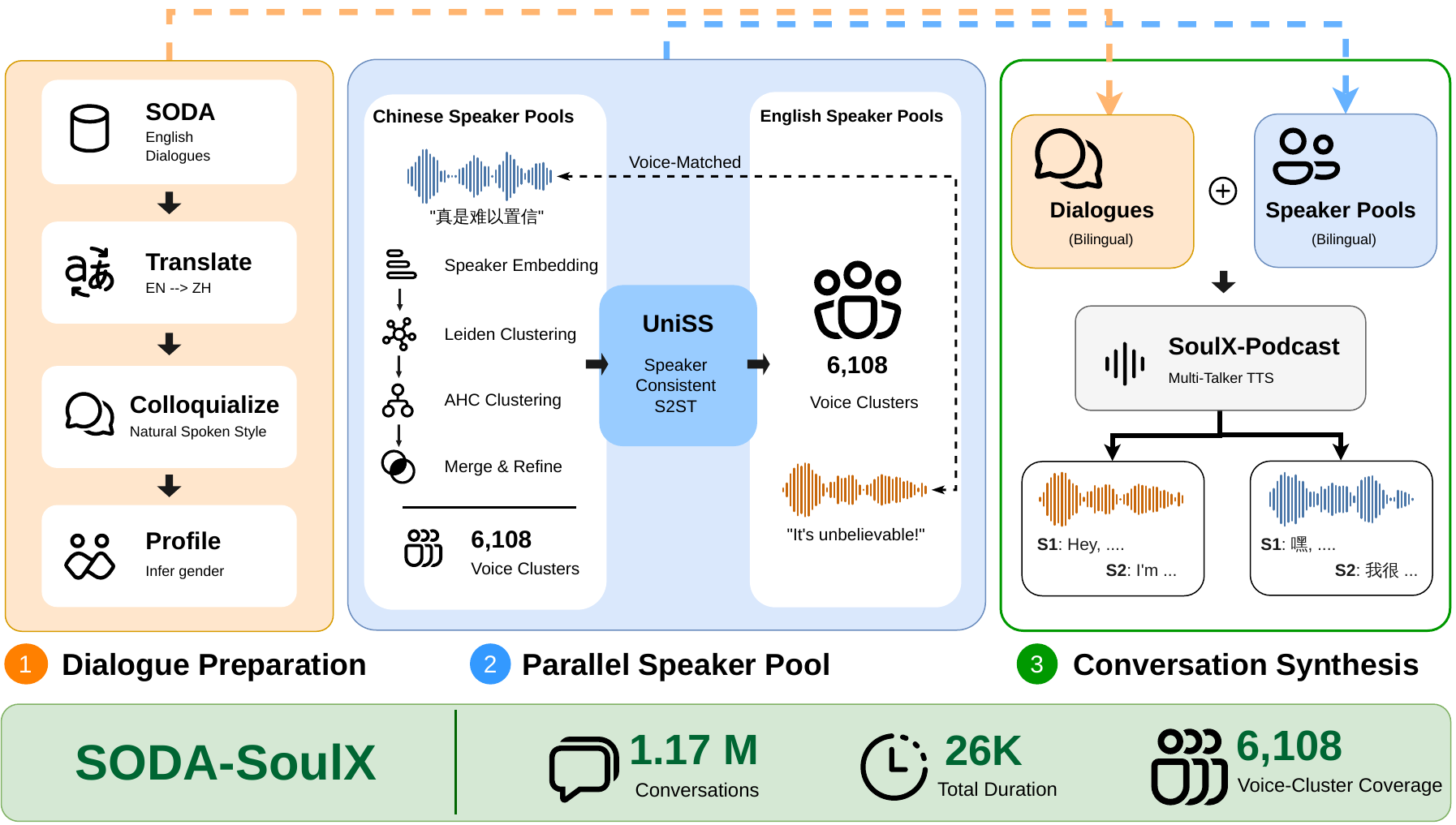}
\end{center}
\caption{Construction of the fully synthetic component of SODA-SoulX. SODA dialogues are translated with aligned
speaker turns, assigned paired Chinese and English voice references, and
rendered as parallel conversations.}
\label{fig:datapipeline}
\end{figure}

Figure~\ref{fig:datapipeline} summarizes the construction described in Section~\ref{sec:dataset}. SODA-SoulX comprises two complementary components: fully synthetic
parallel conversations provide large-scale supervision, while semi-real
conversation pairs retain natural source-side acoustics for domain
adaptation.

\subsection{Fully Synthetic Conversation Construction}
\label{sec:synthstats}

\subsubsection{Dialogue Translation and Colloquialization}
\label{app:translation}

We use two-speaker social dialogues from SODA~\citep{kim2022soda}, which provides explicit speaker roles and turn boundaries. Each complete dialogue is translated into Chinese while preserving its turn order, speaker labels, and one-to-one cross-lingual turn correspondence. During initial testing, we found that those dialogues can produce read-aloud speech when synthesized directly. We therefore apply a colloquialization gate after translation. An LLM first determines whether a dialogue is suitable for spoken interaction. Dialogues identified as overly formal or written in style are rewritten into casual spoken language in both languages, while dialogues already judged conversational are left unchanged. The rewriting prompt requires preservation of semantic content, turn count, speaker labels, and cross-lingual turn correspondence. Translation and colloquialization are performed with Claude Opus 4.6. We also predict the gender of each role for subsequent voice assignment.

\subsubsection{Parallel-Speaker Pool Construction}
\label{app:speaker_pool}

\paragraph{Chinese voice clustering.}
We construct the Chinese voice pool from WeNetSpeech4TTS~\citep{ma2024ws4tts}. Because its speaker labels are not sufficiently reliable for voice assignment, we extract utterance-level CAM++~\citep{wang2023campp} embeddings and apply an over-cluster-then-merge procedure.

We first run Leiden community detection~\citep{traag2019louvain} on a GPU $k$-nearest-neighbor graph with $k=50$, retaining edges with cosine similarity above 0.75. This produces 36,268 communities. We then apply complete-linkage agglomerative hierarchical clustering (AHC)~\citep{murtagh2012algorithms} with a threshold of 0.75 within large communities, producing 73,832 subclusters. Finally, subclusters with cosine similarity above 0.85 are merged, yielding 6,108 voice clusters. These clusters represent acoustically similar voices rather than verified physical speaker identities.

For each cluster, we select the utterance closest to its centroid as the voice reference. A wav2vec2-XLS-R classifier~\citep{babu2021xlsr} assigns a gender label to each cluster, resulting in 2,238 female and 3,870 male entries. These labels are used to assign compatible voices to conversational roles.

\paragraph{Paired English voice references.} We use UniSS~\citep{cheng2025uniss} to create a paired English reference for each Chinese voice after comparing it with Seed-VC~\citep{liu2024seedvc} and VEVO~\citep{zhang2025vevo}. Each of the 6,108 entries thus provides Chinese and English references for the same voice; synthesis uses the reference in the corresponding language.

\subsubsection{Conversational Speech Synthesis}

For each dialogue, we assign one parallel-speaker entry to each role and keep the assignment fixed across languages. SoulX-Podcast~\citep{xie2025soulxpodcast} synthesizes the English and Chinese conversations from the dialogue text and the corresponding voice prompts. The resulting pair shares aligned linguistic content, speaker turns, and cross-lingual voice identities. Each conversation is accompanied by speaker labels and turn timestamps and is encoded with BiCodec to obtain the global and semantic tokens used for training.

This procedure yields 1,171,614 paired conversations containing 4--20 semantically connected turns and 25,976 hours of speech across both language renderings. We partition the conversations into 24 chunks: the first 23 are used for training, and the last is held out. We sample 300 conversations from the held-out chunk for synthetic evaluation.

\subsubsection{Acoustic and Turn-Timing Augmentation}
\label{app:augmentation}

We apply augmentation only to the source side of the synthetic training pairs; the target waveform and its BiCodec tokens remain clean. Because the model is trained for approximately two epochs, the augmented examples are rendered once rather than generated online.

\paragraph{Room reverberation.} We simulate approximately 3,000 room impulse responses with pyroomacoustics~\citep{pyroom}. The simulated rooms cover offices, classrooms or meeting rooms, halls, and cathedrals. Reverberation is applied separately to each speaker before mixing. A speaker's sampled near or far position remains fixed throughout the conversation to approximate spatial consistency.

\paragraph{Additive noise.} Ambient noise, music, and background speech are sampled from MUSAN~\citep{snyder2015musan}. The signal-to-noise ratio is drawn from $\{5,10,15,20\}$\,dB relative to the reverberant mixture, following EEND-style mixing~\citep{fujita2019eend}. A category-dependent offset is applied to babble noise so that background speakers do not dominate the foreground conversation.

\paragraph{Overlapping speech.} SoulX-Podcast initially renders non-overlapping turns. We construct overlap by resampling signed inter-turn gaps measured from real two-speaker recordings in AMI, AliMeeting, and ICSI. Approximately 53\% of sampled gaps are negative. We cap each overlap at half the duration of the shorter participating turn, so at least half of each utterance remains unobstructed. The median overlap duration is approximately 0.8 seconds. Both language renderings use the same gap sequence. Although the input may contain overlap, each supervised semantic-token sequence is extracted from the corresponding clean turn. Overlap augmentation is applied to approximately 12\% of the fully synthetic component of SODA-SoulX.

\paragraph{Sampling.} Reverberation and additive noise are sampled independently with probability 0.7, yielding approximately 21\% reverberation-only, 21\% noise-only, 49\% reverberation-plus-noise, and 9\% unaugmented examples. Semi-real recordings receive no additional augmentation.

\subsection{Semi-Real Conversation Construction}
\label{app:semireal}

\subsubsection{Two-Speaker Conversations}

We use real source conversations from RAMC~\citep{yang2022ramc} and AliMeeting~\citep{yu2022m2met} for Chinese, and AMI~\citep{carletta2005ami} and ICSI~\citep{janin2003icsi} for English. Using the corpus annotations, we extract multi-turn spans containing two speakers and retain the corresponding source waveform, turn boundaries, and speaker labels.

For each span, we translate the speaker-attributed transcript while preserving its turn structure. The target-language turns are synthesized with a consistent voice for each speaker and assembled in the original turn order. All-caps AMI and ICSI transcripts are truecased before translation and synthesis.

We remove examples with missing target speech, less than three seconds of source speech, or a target-to-source duration ratio outside $[0.5,2.0]$. The resulting corpus contains 67,734 two-speaker segments and approximately 310 hours of real source speech (Table~\ref{tab:semisynth}). Adaptation and evaluation use disjoint meeting IDs.

\subsubsection{Speaker-Count Extensions}
\label{app:extdata}

We use the same real-source construction for additional speaker counts. The three- and four-speaker set contains approximately 6,900 meeting spans and 36 hours of real source speech from AMI, ICSI, and AliMeeting. RAMC is excluded because it contains only two-party conversations. We retain spans in which every speaker contributes substantive speech, translate the speaker-attributed transcripts with Claude, and synthesize target turns with CosyVoice3~\citep{du2025cosyvoice3}. We used 400 conversations for evaluation, and the rest for adaptation.

For single-speaker adaptation, we combine the official training and dev splits of Chinese CVSS-T~\citep{jia2022cvss}, totaling approximately 18 hours. We hold out 29 samples internally for development. For the training data of CVSS-T, we re-translate the source transcripts and synthesize the target speech with CosyVoice3, following the same target-generation pipeline as the other semi-real data; while evaluation data are kept as-is.

\subsection{Corpus Statistics}
\label{sec:data_statistics}

Table~\ref{tab:datasummary} summarizes the corpora.

\begin{table*}[t]
\centering
\caption{SODA-SoulX statistics. Upper part shows fully synthetic conversations; lower part shows semi-real conversations. Semi-real durations refer to real source recordings. CVSS-T hours include the 29 internally held-out development samples.}
\label{tab:datasummary}
\label{tab:semisynth}
\small
\setlength{\tabcolsep}{6pt}
\begin{tabular}{lccrr}
\toprule
\textbf{Corpus / Source} & \textbf{Direction} & \textbf{Speakers} & \textbf{Examples} & \textbf{Hours} \\
\midrule
\multicolumn{5}{l}{\textit{Fully synthetic conversations}} \\
SODA-SoulX-Synthetic & EN$\leftrightarrow$ZH & 2 & 1,171,614 & 25,976 \\
\midrule
\multicolumn{5}{l}{\textit{Semi-real conversations}} \\
RAMC       & ZH$\rightarrow$EN & 2 & 11,399 & 102.6 \\
AliMeeting & ZH$\rightarrow$EN & 2 & 28,469 & 92.7 \\
AMI        & EN$\rightarrow$ZH & 2 & 15,945 & 61.8 \\
ICSI       & EN$\rightarrow$ZH & 2 & 11,921 & 52.4 \\
AMI/ICSI/AliMeeting subsets & EN$\leftrightarrow$ZH & 3--4 & $\sim$6,900 & $\sim$36 \\
CVSS-T (train + dev) & ZH$\rightarrow$EN & 1 & -- & $\sim$18 \\
\bottomrule
\end{tabular}
\end{table*}

\begin{figure}[t]
\centering
\includegraphics[width=\linewidth]{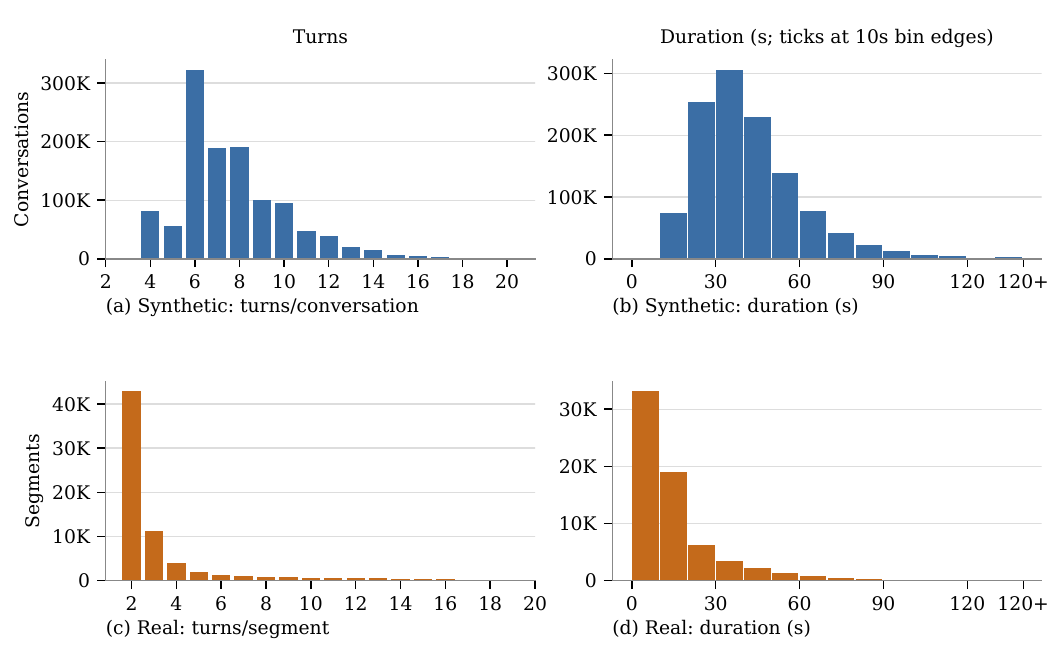}
\caption{Conversation-length distributions of the fully synthetic component of SODA-SoulX (top) and its two-speaker semi-real component (bottom).}
\label{fig:corpusstats}
\end{figure}

For the fully synthetic component, the reported hours include
both language renderings; semi-real durations refer to real
source speech. Fully synthetic conversations contain 4--20 turns,
most commonly 6--8, whereas the two-speaker semi-real segments
contain 2--16 turns and are generally shorter (Fig.~\ref{fig:corpusstats}).

\section{Experimental Protocol and Configuration}
\label{app:experimental-details}

\subsection{Baseline Configurations}
\label{app:baselines}

Table~\ref{tab:baseline_config} lists the components of every system in
Table~\ref{tab:main-merged}, grouped in the same way. Unless stated otherwise, ASR uses
Whisper-large-v3~\citep{radford2022whisper} for English and
Paraformer~\citep{gao2022paraformer} for Chinese, and speech is synthesized with
CosyVoice3~\citep{du2025cosyvoice3}.
For turn-level cascades, we use the corresponding source segment as the voice reference. For conversation-level cascades, we select a single voice reference for each predicted speaker and reuse it across all turns attributed to that speaker.

\paragraph{(a) Turn-level translation.}
The Pure Cascade translates each diarized turn independently with
NLLB-3.3B~\citep{nllb2022}. Its diarizer, pyannote~3.1~\citep{bredin2023pyannote}, is trained
on corpora including AMI and
AliMeeting\footnote{\url{https://huggingface.co/pyannote/segmentation-3.0}}.
In the SoulX-Transcriber cascade, SoulX-Transcriber~\citep{dai2026soulxtranscriber}, which is
also fine-tuned from Qwen3-Omni, jointly diarizes and transcribes the whole conversation, but its
output is still translated turn by turn.
The hybrid baselines segment the conversation with pyannote~3.1 and process each turn
independently with SeamlessM4T~\citep{seamlessm4t2023} in S2ST mode, SeamlessM4T in S2TT mode
followed by CosyVoice3, or UniSS~\citep{cheng2025uniss}.

\paragraph{(b) Conversation-level translation, zero-shot.}
Conv-Cascade keeps the diarization, ASR and TTS stages of the Pure Cascade but replaces NLLB
with zero-shot Qwen3-Omni, which receives all diarized turns of a conversation and translates
them in a single pass. We use either pyannote~3.1 or the newer pyannote Community-1 diarizer;
Conv-Cascade$_{\text{C1}}^{\dagger}$ supplies Community-1 with the oracle number of speakers.
Zero-shot Qwen3-Omni is also evaluated directly in S2TT mode as a text-only baseline. We exclude
its S2ST output from the multi-speaker speech evaluation, since it synthesizes each generation in
a single preset voice and therefore cannot reproduce individual source speakers.

\paragraph{(c) In-domain fine-tuning.}
All three systems are LoRA-fine-tuned from Qwen3-Omni with the same in-domain data and recipe as
\sysname, in roles of increasing scope.
(i)~Conv-Cascade$_{\text{C1}}^{\dagger}$+MT$_{\text{FT}}$ fine-tunes only the conversation-level
MT and keeps the diarizer and ASR of Conv-Cascade$_{\text{C1}}^{\dagger}$.
(ii)~Qwen3-Omni$_{\text{SD-ASR}}$+MT$_{\text{FT}}$ additionally replaces the diarizer and ASR with
a fine-tuned joint diarization and transcription model.
(iii)~Qwen3-Omni$_{\text{FT}}$+TTS is a single model that outputs the speaker count, timestamped
transcripts and timestamped translations in one pass. It shares \sysname's backbone, fine-tuning
data and output scaffold, and differs only in generating text instead of speech.
All three are voiced by CosyVoice3.

\begin{table*}[t]
\centering
\caption{Components of all systems in Table~\ref{tab:main-merged}. Merged cells denote stages
handled jointly by a single model. NLLB-3.3B translates each turn independently; Qwen3-Omni
translates the whole conversation in one pass. FT: LoRA-fine-tuned on in-domain data with the
same recipe as \sysname. $^\dagger$Given the oracle speaker count.}
\label{tab:baseline_config}
\small
\setlength{\tabcolsep}{5pt}
\renewcommand{\arraystretch}{1.15}
\resizebox{\textwidth}{!}{%
\begin{tabular}{|l|c|c|c|c|}
\hline
\textbf{System} & \textbf{SD} & \textbf{ASR} & \textbf{MT} & \textbf{TTS} \\
\hline
\multicolumn{5}{|l|}{\textit{(a) Turn-level translation}} \\
\hline
Pure Cascade
& pyannote 3.1 & Whisper / Paraformer & NLLB-3.3B & CosyVoice3 \\
\hline
SoulX-Transcriber
& \multicolumn{2}{c|}{SoulX-Transcriber} & NLLB-3.3B & CosyVoice3 \\
\hline
Seamless S2TT+TTS
& pyannote 3.1 & \multicolumn{2}{c|}{SeamlessM4T (S2TT)} & CosyVoice3 \\
\hline
Seamless S2ST
& pyannote 3.1 & \multicolumn{3}{c|}{SeamlessM4T (S2ST)} \\
\hline
SD+UniSS
& pyannote 3.1 & \multicolumn{3}{c|}{UniSS} \\
\hline
\multicolumn{5}{|l|}{\textit{(b) Conversation-level translation, zero-shot}} \\
\hline
Conv-Cascade$_{\text{P3.1}}$
& pyannote 3.1 & Whisper / Paraformer & Qwen3-Omni & CosyVoice3 \\
\hline
Conv-Cascade$_{\text{C1}}$
& Community-1 & Whisper / Paraformer & Qwen3-Omni & CosyVoice3 \\
\hline
Conv-Cascade$_{\text{C1}}^{\dagger}$
& Community-1$^{\dagger}$ & Whisper / Paraformer & Qwen3-Omni & CosyVoice3 \\
\hline
Qwen3-Omni
& \multicolumn{3}{c|}{Qwen3-Omni (S2TT)} & -- \\
\hline
\multicolumn{5}{|l|}{\textit{(c) Conversation-level translation, in-domain fine-tuned}} \\
\hline
Conv-Cascade$_{\text{C1}}^{\dagger}$+MT$_{\text{FT}}$
& Community-1$^{\dagger}$ & Whisper / Paraformer & Qwen3-Omni (FT) & CosyVoice3 \\
\hline
Qwen3-Omni$_{\text{SD-ASR}}$+MT$_{\text{FT}}$
& \multicolumn{2}{c|}{Qwen3-Omni$_{\text{SD-ASR}}$ (FT)} & Qwen3-Omni (FT) & CosyVoice3 \\
\hline
Qwen3-Omni$_{\text{FT}}$+TTS
& \multicolumn{3}{c|}{Qwen3-Omni$_{\text{FT}}$} & CosyVoice3 \\
\hline
\hline
\textbf{\sysname} (ours)
& \multicolumn{4}{c|}{\sysname} \\
\hline
\end{tabular}%
}
\end{table*}

\subsection{Conversational MQM Prompt}
\label{app:convmqm}

Conv-MQM adapts the GEMBA-MQM LLM-as-judge protocol~\citep{kocmi2023gembamqm}
to multi-talker conversations. The judge receives the full speaker-tagged
source and translation, checks both turn-level translation errors and
cross-turn discourse errors, and assigns severity-weighted deductions:
critical $-25$, major $-5$, and minor $-1$. The score is zero for an error-free
translation. The system prompt is shown below, with \texttt{\{langpair\}} filled for
each direction and line breaks added for display.

\begin{Verbatim}[
  fontsize=\scriptsize,
  breaklines=true,
  breakanywhere=true
]
You are an expert evaluator of DIALOGUE machine translation ({langpair}).
You are given a full multi-speaker conversation: the SOURCE (with speaker tags
S1/S2/...) and its machine TRANSLATION (same speaker tags). There is NO human
reference -- judge quality directly from source vs translation.

Identify all errors and classify each. Beyond sentence-level errors, you MUST also
check CONVERSATION-LEVEL (discourse) issues that only appear across turns:
- Cross-turn coreference / ENTITY CONSISTENCY: is each entity (person name, place,
  pronoun, referring expression) rendered CONSISTENTLY across all its mentions? The
  test is INTERNAL consistency, NOT fidelity to the source spelling. A proper name
  kept the SAME way in every turn is CORRECT even if the spelling slightly differs
  from the source. Only flag an error when the SAME entity is rendered DIFFERENTLY
  across turns (e.g. "Kamyia" in turn 1 but "Kamia" in turn 3), or attributed to the
  wrong speaker.
- Speaker tone / register consistency: does each speaker keep a consistent
  voice/register across their turns?
- Overall coherence & cohesion: do the turns connect naturally, are discourse
  connectives and reference chains intact, no abrupt breaks?
Plus standard sentence-level MQM: accuracy (addition, mistranslation, omission,
untranslated), fluency (grammar, punctuation, register, spelling, inconsistency),
style (awkward), terminology, non-translation.

IMPORTANT -- do NOT penalize the following (they are expected, not errors):
- ASR-origin artifacts: the source is ASR output, so minor phonetic
  misspellings/transliterations of proper names (e.g. Tasneem->Tasneen) that are
  FAITHFULLY carried into the translation are NOT translation errors. Only proper-name
  issues that are TRANSLATION choices (inconsistent across turns, or a real
  mistranslation) count.
- Code-switching: keeping proper names and common borrowed words in the ORIGINAL
  language (e.g. leaving "Sarah" as "Sarah" in a Chinese translation, or occasional
  English words in Chinese / vice versa) is INTENTIONAL and CORRECT. Do NOT flag
  retained source-language names/words as "untranslated text" or "non-translation".
  Only flag as untranslated when a whole meaningful segment that SHOULD have been
  translated was left in the source language.

Each error is critical / major / minor, judged by IMPACT ON COMPREHENSION. Deduct
points: critical=-25, major=-5, minor=-1. Be calibrated and conservative: a small
proper-name spelling variance is at most minor; reserve major for errors that
genuinely disrupt meaning/flow; reserve critical for errors that block comprehension.
For discourse errors, indicate the turns involved.

Output format EXACTLY:
Errors:
- [severity] [category] (turns involved) -- <error span> : <brief reason>
(one line per error; write "none" if no errors)
Score: <sum of deductions, 0 if none>
\end{Verbatim}


\section{Additional Experimental Results}
\label{app:additional-results}

\subsection{DER results for each meeting}
\label{app:der_each_meeting}

Table~\ref{tab:der-per-corpus} provides the detailed DER results for each real meeting.

\begin{table}[t]
\centering
\caption{
Source-side speaker diarization error rate (DER, \%, $\downarrow$) on real-eval, broken down by meeting corpus.
English sources (AMI, ICSI) are evaluated in the en$\to$zh direction and Chinese sources (RAMC, AliMeeting) in zh$\to$en; 100 conversations per corpus.
For systems with an external diarizer, DER is that of the diarizer's speaker turns and is therefore shared by all systems using the same front end. DER is computed per conversation without collar and including overlap, then averaged over each corpus; direction-level averages are reported in Table~\ref{tab:main-merged}.
Systems as in Table~\ref{tab:main-merged}. \emph{Diarization}: external front end used by the system, or \emph{Native} if the system predicts speakers itself; $^\dagger$given the true speaker count.
Qwen3-Omni$_{\text{SD-ASR}}$ is a separate front end, fine-tuned for joint transcription and diarization (Table~\ref{tab:main-merged}).
$^\ast$Fewer than 100 conversations scored (99 AliMeeting, 98 RAMC).
Best per column in \textbf{bold}; ties at the shown precision are all bold.
}
\label{tab:der-per-corpus}
\small
\setlength{\tabcolsep}{5pt}
\renewcommand{\arraystretch}{1.1}
\begin{tabular}{@{}ll cc cc@{}}
\toprule
& & \multicolumn{2}{c}{\textbf{English source} (en$\to$zh)} & \multicolumn{2}{c}{\textbf{Chinese source} (zh$\to$en)} \\
\cmidrule(lr){3-4} \cmidrule(lr){5-6}
\textbf{System} & \textbf{Diarization} & AMI & ICSI & RAMC & AliMeeting \\
\midrule
\multicolumn{6}{@{}l}{\textbf{(a) Turn-level translation}} \\
Pure Cascade & pyannote 3.1 & 26.4 & 29.7 & 25.3 & 13.2 \\
SoulX-Transcriber & Native & 19.7 & 19.6 & 12.9$^\ast$ & 8.1$^\ast$ \\
Seamless S2TT+TTS & pyannote 3.1 & 26.4 & 29.7 & 25.3 & 13.2 \\
Seamless S2ST & pyannote 3.1 & 26.4 & 29.7 & 25.3 & 13.2 \\
SD+UniSS & pyannote 3.1 & 26.4 & 29.7 & 25.3 & 13.2 \\
\midrule
\multicolumn{6}{@{}l}{\textbf{(b) Conversation-level translation}} \\
Qwen3-Omni & Native & 35.0 & 27.5 & 25.2 & 27.3 \\
Conv-Cascade$_{\text{P3.1}}$ & pyannote 3.1 & 26.4 & 29.7 & 25.3 & 13.2 \\
Conv-Cascade$_{\text{C1}}$ & Community-1 & 29.6 & 31.1 & 28.5 & 18.8 \\
Conv-Cascade$_{\text{C1}}^{\dagger}$ & Community-1$^\dagger$ & 24.3 & 29.6 & 24.3 & 12.8 \\
\midrule
\multicolumn{6}{@{}l}{\textbf{(c) Conversation-level translation, in-domain fine-tuned}} \\
Conv-Cascade$_{\text{C1}}^{\dagger}$+MT$_{\text{FT}}$ & Community-1$^\dagger$ & 24.3 & 29.6 & 24.3 & 12.8 \\
Qwen3-Omni$_{\text{SD-ASR}}$+MT$_{\text{FT}}$ & Qwen3-Omni$_{\text{SD-ASR}}$ & \textbf{4.0} & \textbf{10.2} & \textbf{7.8} & 0.5 \\
Qwen3-Omni$_{\text{FT}}$+TTS & Native & 6.0 & 10.6 & 9.2 & 0.4 \\
\rowcolor{gray!12}
\textbf{\sysname} (ours) & \textbf{Native} & \textbf{4.0} & 14.5 & 7.9 & \textbf{0.2} \\
\bottomrule
\end{tabular}
\end{table}






\subsection{Complete Results Noise and Competing Speakers}
\label{app:noise}
Table~\ref{tab:noisereal} provides the complete direction-specific results summarized in Section~\ref{sec:robustness}. For consistency across conditions, we independently rerun inference on clean inputs as part of the robustness evaluation. The resulting clean scores may therefore differ from those reported in the main experiments.

\begin{table}[t]
\centering
\caption{Complete noise and competing-speaker results on real conversations. SAgBLEU is computed from the generated translation text. Subscripts (c) and (u) denote COMUS and UniSS+pyannote, respectively, and DER is reported in percent. Clean scores are obtained from an independent inference pass under the same evaluation protocol as the corrupted conditions and serve as the baselines for computing retention. The competing 5-dB condition is an extreme stress test.}
\label{tab:noisereal}
\resizebox{\linewidth}{!}{%
\begin{tabular}{llcccccc}
\toprule
\textbf{Condition} & \textbf{Dir.}
& $\mathbf{SAgBLEU}_{c}$
& $\mathbf{Retain}_{c}$
& $\mathbf{DER}_{c}$ (\%)
& $\mathbf{SAgBLEU}_{u}$
& $\mathbf{Retain}_{u}$
& $\mathbf{DER}_{u}$ (\%) \\
\midrule
Clean           & EN$\rightarrow$ZH & 36.1 & 100\% &  7.8 & 14.9 & 100\% & 22.6 \\
Clean           & ZH$\rightarrow$EN & 26.8 & 100\% &  6.7 & 11.0 & 100\% & 15.0 \\
Noise 15 dB     & EN$\rightarrow$ZH & 34.9 & 96.6\% & 10.4 & 13.8 & 92.6\% & 24.9 \\
Noise 15 dB     & ZH$\rightarrow$EN & 26.3 & 98.2\% &  5.5 & 10.9 & 99.4\% & 19.2 \\
Noise 10 dB     & EN$\rightarrow$ZH & 31.9 & 88.4\% & 16.0 & 13.0 & 87.3\% & 25.9 \\
Noise 10 dB     & ZH$\rightarrow$EN & 26.1 & 97.5\% &  9.2 & 10.9 & 99.7\% & 16.4 \\
Noise 5 dB      & EN$\rightarrow$ZH & 31.3 & 86.6\% & 16.2 & 10.5 & 70.1\% & 30.5 \\
Noise 5 dB      & ZH$\rightarrow$EN & 24.4 & 90.9\% &  8.6 &  9.5 & 86.8\% & 17.9 \\
Competing 15 dB & EN$\rightarrow$ZH & 28.0 & 77.6\% & 32.2 & 11.2 & 75.3\% & 38.7 \\
Competing 15 dB & ZH$\rightarrow$EN & 22.2 & 83.0\% & 14.6 &  9.6 & 87.3\% & 35.9 \\
Competing 10 dB & EN$\rightarrow$ZH & 19.7 & 54.6\% & 33.4 &  9.6 & 64.3\% & 43.2 \\
Competing 10 dB & ZH$\rightarrow$EN & 21.0 & 78.2\% & 30.0 &  7.4 & 67.6\% & 42.5 \\
Competing 5 dB  & EN$\rightarrow$ZH & 12.5 & 34.7\% & 39.6 &  4.4 & 29.2\% & 41.7 \\
Competing 5 dB  & ZH$\rightarrow$EN & 14.1 & 52.5\% & 41.5 &  7.1 & 64.7\% & 53.3 \\
\bottomrule
\end{tabular}%
}
\end{table}

\subsection{Performance across Conversation Lengths}

\begin{figure}[t]
\centering
\includegraphics[width=0.72\linewidth]{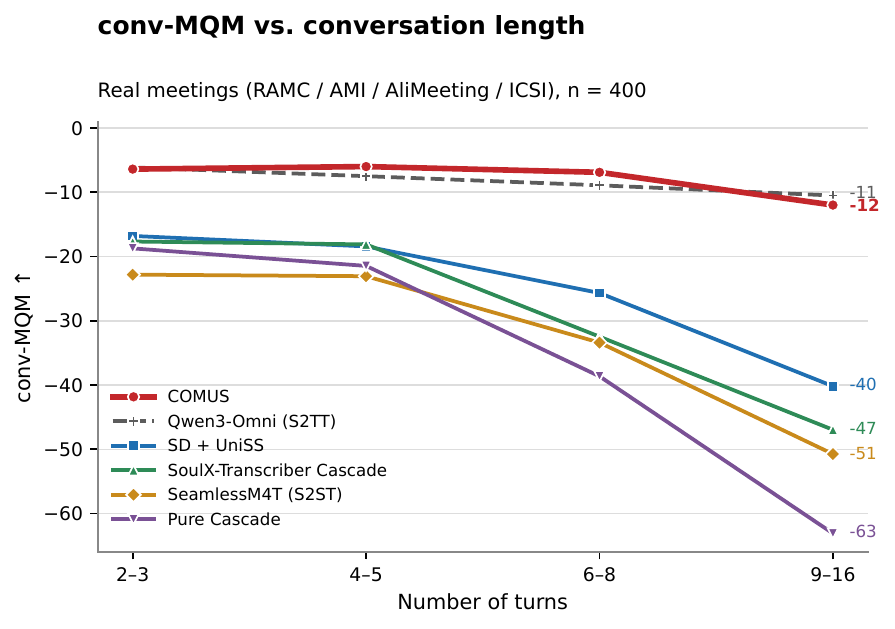}
\caption{Conversation-level translation quality as a function of the number
of turns.}
\label{fig:turns}
\end{figure}

Figure~\ref{fig:turns} groups real conversations by turn count. \sysname{} and Qwen3-Omni S2TT, which process the full conversation jointly, show a more moderate conv-MQM decrease than segment-wise cascades as conversations become longer. This analysis suggests that translating the conversation as a whole helps preserve translation consistency across extended context.

\subsection{Scaling from One to Four Speakers}
\label{sec:speaker_scaling}

We also include the 18 hours of CVSS-T (train + dev) and 36 hours
of three- and four-speaker meetings data in the semi-real adaptation and evaluate the performance on disjoint evaluation data.

\subsubsection{Single-Speaker S2ST}
\label{sec:cvss}

As shown in Table~\ref{tab:cvss}, on CVSS-T ZH$\rightarrow$EN, \sysname{} obtains an ASR-BLEU of 24.00, closely matching the reproduced UniSS result of 24.09. It also obtains higher UTMOS and reference-free MQM in this reproduced comparison with UniSS. These results indicate that conversational adaptation does not substantially reduce the model's conventional single-speaker S2ST ability.

\begin{table*}[t]
\centering
\caption{Single-speaker S2ST on CVSS-T ZH$\rightarrow$EN. $^\ast$ denotes a number reported by UniSS.}
\label{tab:cvss}
\small
\begin{tabular}{llcccc}
\toprule
\textbf{Category} & \textbf{System} & \textbf{ASR-BLEU} & \textbf{BLEU} & \textbf{UTMOS} & \textbf{MQM} \\
\midrule
Cascaded & 3-Stage$^\ast$ & 16.62 & 17.08 & 3.50 & -- \\
Cascaded & 2-Stage$^\ast$ & 20.86 & 22.20 & 3.48 & -- \\
S2ST & Seamless-L$^\ast$ & 17.67 & 21.95 & \textbf{4.04} & -- \\
S2ST & UniSS-Q$^\ast$ & \textbf{24.28} & 26.28 & 3.86 & -- \\
S2ST & UniSS-Q, reproduced & 24.09 & 24.89 & 3.78 & $-8.71$ \\
S2TT & Qwen3-Omni & -- & \textbf{28.60} & -- & $-4.54$ \\
MT & Claude Opus 4.6 & -- & 28.16 & -- & \textbf{$\textbf{-0.58}$} \\
\midrule
\textbf{Ours} & \textbf{\sysname} & 24.00 & 26.22 & 4.02 & $-7.35$ \\
\bottomrule
\end{tabular}
\end{table*}

\subsubsection{Three- and Four-Speaker Conversations}
\label{sec:multispk}

For three-speaker conversations shown in Table~\ref{tab:multispk}, \sysname{} retains relatively strong translation and source-side speaker-attribution performance. Relative to the UniSS-based cascade, DER decreases from
43.8\% to 23.9\% for EN$\rightarrow$ZH and from 26.6\% to
5.3\% for ZH$\rightarrow$EN. Performance decreases more for four-speaker conversations, and some outputs represent four speakers with only three generated indices. This degradation is consistent with the smaller amount of multi-party adaptation data and the greater difficulty of binding more voices to their turns. 

\begin{table}[t]
\centering
\caption{Multi-speaker extended study on 3- and 4-speaker conversations. Each cell reports
\textbf{EN$\rightarrow$ZH~$|$~ZH$\rightarrow$EN}. SAgBLEU$\uparrow$; DER (\%)$\downarrow$. \emph{The
comparison is asymmetric}: \sysname{} is fine-tuned on 3--4-speaker data, whereas UniSS+pyannote
runs zero-shot; we report it to bound cascade behavior, not as a matched comparison. At four speakers, some outputs collapse four input speakers into
three generated speaker indices.}
\label{tab:multispk}
\setlength{\tabcolsep}{6pt}
\begin{center}
\small
\begin{tabular}{clcc}
\toprule
\textbf{\#Spk} & \textbf{System}
& \textbf{SAgBLEU} $\uparrow$
& \textbf{DER (\%)} $\downarrow$ \\
\midrule
3-spk & COMUS            & 30.7 $\mid$ 23.0 & 23.9 $\mid$ 5.3 \\
      & UniSS + pyannote & 16.1 $\mid$ 12.0 & 43.8 $\mid$ 26.6 \\
\midrule
4-spk & COMUS            & 29.2 $\mid$ 21.6 & 33.8 $\mid$ 21.1 \\
      & UniSS + pyannote & 17.5 $\mid$ 11.6 & 47.7 $\mid$ 32.5 \\
\bottomrule
\end{tabular}
\end{center}
\end{table}

\subsection{Leave-Datasets-Out Generalization}
\label{sec:generalize}

To separate transferable real-domain adaptation from dataset memorization, we fine-tune a model only on ICSI for EN$\rightarrow$ZH and RAMC for ZH$\rightarrow$EN, then evaluate it on unseen AMI and AliMeeting meetings. Compared with no fine-tuning, the held-out model improves on both datasets (Table~\ref{tab:generalize}); on AliMeeting it is close to Qwen3-Omni S2TT. This suggests that real-domain adaptation transfers across meeting corpora rather than merely memorizing the training data.

\begin{table*}[t]
\centering
\caption{Leave-datasets-out translation SAgBLEU. $\star$ marks a dataset excluded
from the held-out model's fine-tuning data.}
\label{tab:generalize}
\small
\begin{tabular}{lcccc}
\toprule
\textbf{System} & \textbf{$\star$AMI} & \textbf{ICSI} & \textbf{RAMC} & \textbf{$\star$AliMeeting} \\
\midrule
Qwen3-Omni S2TT & 26.9 & 27.7 & 21.8 & 20.8 \\
\sysname{}, without FT & 25.4 & 22.9 & 10.5 & 11.1 \\
\sysname{}, FT on all & \textbf{34.8} & 32.5 & \textbf{22.4} & \textbf{25.5} \\
\midrule
\sysname{}, FT on ICSI and RAMC & 32.3 & \textbf{33.7} & 21.1 & 20.9 \\
\bottomrule
\end{tabular}
\end{table*}

\section{Subjective Evaluation and Validation}




\subsection{Subjective Listening Evaluation}
\label{app:listening}
\begin{figure}[t]
\centering
\includegraphics[width=0.9\linewidth]{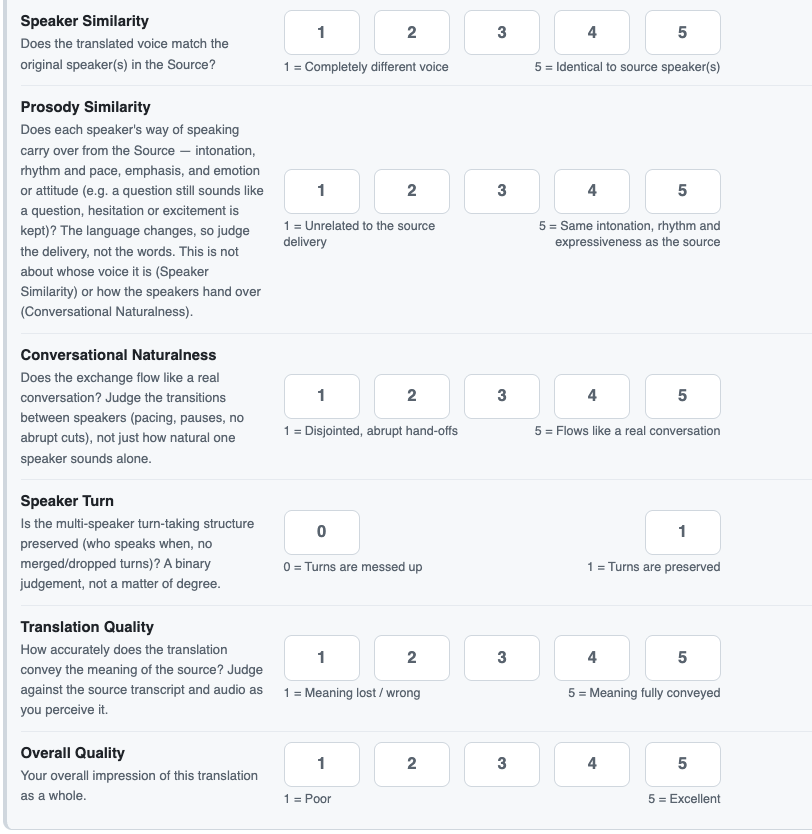}
\caption{The 1--5 rating portion of the listening interface.}
\label{fig:subject_interface}
\end{figure}

Eighteen valid listeners, native Chinese speakers fluent in English, took part in the test.
Each listener rated the same 20 real two-speaker conversations (10 per direction) from each of
four systems: Conv-Cascade$_{\text{C1}}^{\dagger}$, SD+UniSS, Qwen3-Omni$_{\text{FT}}$+TTS and
\sysname. The conversations are 10--35\,s long, a range that covers 70\% of real-eval
conversations. System order was randomized and system identities were hidden.
For each output, listeners gave five 1--5 ratings (speaker similarity, prosody similarity,
conversational naturalness, translation quality and overall quality) and one binary judgment of
whether the output preserves the speaker-turn structure, following the questions in
Table~\ref{tab:listening_dimensions}. Figure~\ref{fig:subject_interface} shows the rating
portion of the interface.

\paragraph{Aggregation.}
For each system and measure, we first average each listener's scores over the 20 conversations
and then report the mean over the 18 listeners. Speaker-turn accuracy is the fraction of
listener--conversation judgments marked correct. Table~\ref{tab:subjective} reports results
averaged over both directions, and Table~\ref{tab:subjective-dir} reports them per direction.

\paragraph{Statistical testing.}
We compare each baseline with \sysname\ using two-sided paired tests.
For the 1--5 ratings, we apply the Wilcoxon signed-rank test to the 18 paired per-listener
averages. For speaker-turn accuracy, we apply the exact McNemar test to the paired binary
judgments for each listener--conversation pair.
$p$-values are corrected with the Holm--Bonferroni method across the three baselines and six
measures. We also compute 95\% bootstrap confidence intervals of the paired difference by
resampling listeners with replacement.
A baseline is marked as significantly worse than \sysname\ ($^{*}$ in
Table~\ref{tab:subjective}) only if the corrected $p<0.05$ and the confidence interval excludes
zero.

\begin{table}[t]
\centering
\caption{Questions used in the listening evaluation. The first five receive
1--5 ratings; speaker-turn accuracy receives one binary judgment per
conversation.}
\label{tab:listening_dimensions}
\small
\setlength{\tabcolsep}{3pt}
\begin{tabular}{lp{0.68\linewidth}}
\toprule
\textbf{Dimension} & \textbf{Question answered by the listener} \\
\midrule
Speaker similarity & Does the translated voice match the corresponding source speaker? \\
Prosody similarity & Does the speech prosody of the translated speech follow that of the source speech? \\
Conversational naturalness & Does the exchange flow naturally, including pacing, pauses, and speaker transitions? \\
Translation quality & Does the translated conversation convey the meaning of the source? \\
Overall quality & What is the listener's overall impression of the translated conversation? \\
Speaker-turn accuracy & Do the output turns correspond to the input turns and speakers? \\
\bottomrule
\end{tabular}
\end{table}

\begin{table*}[t]
\centering
\caption{Subjective evaluation results for each translation direction, with 10 conversations per direction. The listeners, statistics, and significance tests are the same as in Table~\ref{tab:subjective}. $^{*}$ marks a baseline that \sysname\ outperforms significantly: the paired test against \sysname\ (Wilcoxon signed-rank, or exact McNemar for Spk.-Turn Acc.) gives a Holm-corrected $p<0.05$, and the 95\% bootstrap confidence interval of the paired difference excludes zero. The best mean in each column is shown in bold.}
\label{tab:subjective-dir}
\small
\setlength{\tabcolsep}{5pt}
\begin{tabular}{@{}lcccccc@{}}
\toprule
\textbf{System}
& \begin{tabular}[b]{@{}c@{}}\textbf{Spk.-Turn}\\\textbf{Acc.} $\uparrow$\end{tabular}
& \begin{tabular}[b]{@{}c@{}}\textbf{Spk.}\\\textbf{Sim.} $\uparrow$\end{tabular}
& \begin{tabular}[b]{@{}c@{}}\textbf{Pros.}\\\textbf{Sim.} $\uparrow$\end{tabular}
& \begin{tabular}[b]{@{}c@{}}\textbf{Conv.}\\\textbf{Nat.} $\uparrow$\end{tabular}
& \begin{tabular}[b]{@{}c@{}}\textbf{Trans.}\\\textbf{Qual.} $\uparrow$\end{tabular}
& \begin{tabular}[b]{@{}c@{}}\textbf{Overall}\\\textbf{Quality} $\uparrow$\end{tabular}
\\
\midrule
\multicolumn{7}{@{}l}{\textit{EN$\rightarrow$ZH (AMI, ICSI)}} \\
Conv-Cascade$_{\text{C1}}^{\dagger}$
& $0.34^{*}$
& $2.64^{*}$
& $2.35^{*}$
& $2.35^{*}$
& $2.46^{*}$
& $2.27^{*}$
\\
SD+UniSS
& $0.36^{*}$
& $2.86^{*}$
& $2.43^{*}$
& $2.30^{*}$
& $2.22^{*}$
& $2.09^{*}$
\\
Qwen3-Omni$_{\text{FT}}$+TTS
& $\mathbf{0.87}$
& $\mathbf{3.35}$
& $3.33$
& $3.41$
& $3.58$
& $3.41$
\\
\textbf{\sysname}
& $0.84$
& $3.32$
& $\mathbf{3.44}$
& $\mathbf{3.51}$
& $\mathbf{3.63}$
& $\mathbf{3.46}$
\\
\midrule
\multicolumn{7}{@{}l}{\textit{ZH$\rightarrow$EN (AliMeeting, RAMC)}} \\
Conv-Cascade$_{\text{C1}}^{\dagger}$
& $0.54^{*}$
& $3.14^{*}$
& $2.99^{*}$
& $3.22$
& $3.22^{*}$
& $2.98^{*}$
\\
SD+UniSS
& $0.55^{*}$
& $3.22^{*}$
& $2.96^{*}$
& $2.87^{*}$
& $2.91^{*}$
& $2.73^{*}$
\\
Qwen3-Omni$_{\text{FT}}$+TTS
& $0.96$
& $3.50$
& $3.41$
& $\mathbf{3.69}$
& $\mathbf{3.88}$
& $\mathbf{3.69}$
\\
\textbf{\sysname}
& $\mathbf{0.99}$
& $\mathbf{3.65}$
& $\mathbf{3.46}$
& $3.48$
& $3.81$
& $3.58$
\\
\bottomrule
\end{tabular}
\end{table*}

\subsection{Human Validation of GPT-generated Translations}
\label{app:translation_validation}
To assess the reliability of LLM-generated transations, we conduct a human evaluation on two sets of data: (1) \textbf{Experimental datasets}. We sample 60 excerpts from test set of SODA, AMI and AliMeeting (20 per dataset) to assess translation quality on data used in our experiments. (2) \textbf{XDailyDialogue}. We additionally introduce XDailyDialog~\citep{xdailydialog}, a multilingual conversational corpus containing manually labeled Chinese references, to provide a human-translation reference point. We evaluated 20 excerpts with original translations and 20 excepts with GPT-5.5 translations with the same prompt used for our experimental datasets.

Five bilingual annotators with proficiency in translation assess semantic adequacy and target-language naturalness on separate five-point scales and identify major semantic errors. No external LLMs or translation software are used during annotation.

Table~\ref{tab:human_ref_experimental} and Table~\ref{tab:human_ref_xdailydialog} report the results for the experimental datasets and XDailyDialog, respectively. The GPT-generated translations receive high adequacy and naturalness ratings across both sets. Although the published references and GPT translations in XDailyDialog were evaluated on different source dialogues, the consistently high human ratings suggest that GPT-generated translations are semantically accurate and natural, supporting their reliability as evaluation references.

\begin{table}[t]
\centering
\caption{Human evaluation of GPT-generated reference translations
on the experimental datasets. $N$ denotes the number of evaluated excerpts.
Each excerpt was independently assessed by five annotators.
Major error is the percentage of affirmative judgments
among all annotator--excerpt pairs, without adjudication.}
\label{tab:human_ref_experimental}
\small
\begin{tabular}{llrccc}
\toprule
Dataset & Direction & $N$ & Adequacy $\uparrow$
& Naturalness $\uparrow$ & Major error $\downarrow$ \\
\midrule
SODA       & EN$\rightarrow$ZH & 20 & 4.86 & 4.80 & 0.0\% (0/100) \\
AMI        & EN$\rightarrow$ZH & 20 & 4.72 & 4.49 & 0.0\% (0/100) \\
AliMeeting & ZH$\rightarrow$EN & 20 & 4.60 & 4.49 & 3.0\% (3/100) \\
\midrule
\textbf{Overall} & -- & \textbf{60}
& \textbf{4.73} & \textbf{4.59} & \textbf{1.0\% (3/300)} \\
\bottomrule
\end{tabular}

\vspace{2pt}
\end{table}

\begin{table}[t]
\centering
\caption{Human evaluation of published references and
GPT-generated translations on XDailyDialog. Published references and GPT translations were evaluated
on non-overlapping source dialogues; the comparison is unpaired.
For ZH$\rightarrow$EN, the published reference is the original
English dialogue rather than a separately produced human
reverse translation.}
\label{tab:human_ref_xdailydialog}
\small
\begin{tabular}{llrccc}
\toprule
Direction & Reference & $N$ & Adequacy $\uparrow$
& Naturalness $\uparrow$ & Major error $\downarrow$ \\
\midrule
EN$\rightarrow$ZH & Published GT & 10 & 4.86 & 4.70 & 0.0\% (0/50) \\
EN$\rightarrow$ZH & GPT          & 10 & 4.86 & 4.88 & 0.0\% (0/50) \\
ZH$\rightarrow$EN & Published GT & 10 & 4.58 & 4.74 & 10.0\% (5/50) \\
ZH$\rightarrow$EN & GPT          & 10 & 4.94 & 4.90 & 0.0\% (0/50) \\
\midrule
\textbf{Overall} & \textbf{Published GT} & \textbf{20}
& \textbf{4.72} & \textbf{4.72} & \textbf{5.0\% (5/100)} \\
\textbf{Overall} & \textbf{GPT} & \textbf{20}
& \textbf{4.90} & \textbf{4.89} & \textbf{0.0\% (0/100)} \\
\bottomrule
\end{tabular}

\vspace{2pt}
\end{table}

\section{Limitation}
\label{app:limitation}

The main limitation of \sysname\ is translation quality on long conversations.
Table~\ref{tab:length} breaks down spoken translation quality by conversation duration. On the
shortest quartile, \sysname\ matches Qwen3-Omni$_{\text{FT}}$+TTS (95\% CIs
$[-5.1, +5.1]$~$|$~$[-2.8, +3.3]$). The gap appears only on the longest quartile
($+9.6$~$|$~$+4.9$; $[+3.7, +16.2]$~$|$~$[+2.9, +7.1]$) and has two sources.

First, \sysname's text translation gains less from long context. Its text SAtBLEU gap to
Qwen3-Omni$_{\text{FT}}$ grows from $+1.4$~$|$~$+1.6$ to $+6.4$~$|$~$+4.3$, which accounts for
two thirds of the EN$\rightarrow$ZH gap and most of the ZH$\rightarrow$EN gap. We hypothesize
that this is because speech dominates its training targets: 75\% of target tokens are speech,
rising to 80--85\% for conversations over 80\,s. Rebalancing the text and speech losses would
test this.

Second, generating long speech-token sequences is harder. \sysname's speech tokens grow from
537~$|$~819 per conversation in the shortest quartile to 2,011~$|$~3,188 in the longest (up to
6,843 of an 8,192-token output shared with the transcript and translation). The share of
conversations with at least one unspoken turn rises from 0\% to 20\%~$|$~14\%, and 7 of the 8
conversations with a complete translation but no speech are in the longest quartile. In
EN$\rightarrow$ZH, the SAtBLEU drop from \sysname's text to its speech grows from 0.8 to 6.2,
compared with 2.0 to 2.9 for CosyVoice3, adding $+3.2$ of the $+9.6$ gap. In ZH$\rightarrow$EN,
this part is small ($+0.6$).

Both costs come from generating speech within the same model, which text-output systems avoid.
A more compact speech tokenizer, for example with a lower frame rate or coarse-to-fine
factorisation, would shorten the speech sequence and leave more capacity and output budget for
the content. In return, \sysname\ produces more natural speech (UTMOS 3.38~$|$~3.79 vs.\
2.92~$|$~3.53) and higher ZH$\rightarrow$EN speaker similarity (0.89 vs.\ 0.85), and listeners
rate it on par with Qwen3-Omni$_{\text{FT}}$+TTS. However, our listening test covers only
10--35\,s conversations, so whether listeners perceive the long-conversation gap remains open.

\begin{table}[t]
\centering
\def\pairL#1#2#3{\makebox[\widthof{#1}][r]{#2}\,$|$\,\makebox[\widthof{#1}][l]{#3}}
\def\pLB#1#2{\pairL{00.0}{#1}{#2}}      
\def\pLD#1#2{\pairL{$+0.0$}{#1}{#2}}    
\def\pLR#1#2{\pairL{00--000}{#1}{#2}}   
\caption{
Translation quality by source conversation duration on real-eval; each cell reports
EN$\rightarrow$ZH\,$|$\,ZH$\rightarrow$EN.
Conversations are split into duration quartiles of 50 per direction.
SAtASR-BLEU scores the spoken output; $\Delta$ = Qwen3-Omni$_{\text{FT}}$+TTS $-$ \sysname,
for spoken (SAtASR-BLEU) and text (SAtBLEU) output.
On the shortest quartile the spoken gap is not significant
(95\% CI $[-5.1, +5.1]$\,$|$\,$[-2.8, +3.3]$); on the longest it is
($[+3.7, +16.2]$\,$|$\,$[+2.9, +7.1]$).
}
\label{tab:length}
\small
\setlength{\tabcolsep}{4pt}
\renewcommand{\arraystretch}{1.1}
\begin{tabular}{@{}ll cc cc@{}}
\toprule
& & \multicolumn{2}{c}{\textbf{Spoken SAtASR-BLEU} $\uparrow$}
& \multicolumn{2}{c}{$\boldsymbol{\Delta}$ \textbf{(FT+TTS} $-$ \textbf{\sysname)}} \\
\cmidrule(lr){3-4} \cmidrule(lr){5-6}
& \textbf{Duration (s)} & \sysname
& \begin{tabular}[b]{@{}c@{}}Qwen3-Omni$_{\text{FT}}$\\+TTS\end{tabular}
& Spoken & Text \\
\midrule
Q1 & \pLR{10--14}{10--18}   & \pLB{31.5}{23.1} & \pLB{31.6}{23.4} & \pLD{$+0.2$}{$+0.3$} & \pLD{$+1.4$}{$+1.6$} \\
Q2 & \pLR{14--23}{18--27}   & \pLB{32.4}{20.8} & \pLB{36.8}{22.5} & \pLD{$+4.4$}{$+1.7$} & \pLD{$+3.5$}{$+3.5$} \\
Q3 & \pLR{23--34}{28--44}   & \pLB{33.8}{18.7} & \pLB{35.6}{21.7} & \pLD{$+1.8$}{$+3.0$} & \pLD{$+2.2$}{$+1.8$} \\
Q4 & \pLR{34--219}{46--111} & \pLB{30.0}{19.0} & \pLB{39.6}{24.0} & \pLD{$\mathbf{+9.6}$}{$\mathbf{+4.9}$} & \pLD{$+6.4$}{$+4.3$} \\
\bottomrule
\end{tabular}
\end{table}

\end{document}